\PassOptionsToPackage{unicode}{hyperref}
\PassOptionsToPackage{hyphens}{url}
\PassOptionsToPackage{dvipsnames,svgnames,x11names}{xcolor}
\documentclass[
]{article}
\usepackage{xcolor}
\usepackage{amsmath,amssymb}
\usepackage{iftex}
\ifPDFTeX
  \usepackage[T1]{fontenc}
  \usepackage[utf8]{inputenc}
  \usepackage{textcomp} %
\else %
  \usepackage{unicode-math} %
  \defaultfontfeatures{Scale=MatchLowercase}
  \defaultfontfeatures[\rmfamily]{Ligatures=TeX,Scale=1}
\fi
\usepackage{lmodern}
\ifPDFTeX\else
\fi
\IfFileExists{upquote.sty}{\usepackage{upquote}}{}
\IfFileExists{microtype.sty}{%
  \usepackage[]{microtype}
  \UseMicrotypeSet[protrusion]{basicmath} %
}{}
\makeatletter
\@ifundefined{KOMAClassName}{%
  \IfFileExists{parskip.sty}{%
    \usepackage{parskip}
  }{%
    \setlength{\parindent}{0pt}
    \setlength{\parskip}{6pt plus 2pt minus 1pt}}
}{%
  \KOMAoptions{parskip=half}}
\makeatother
\makeatletter
\ifx\paragraph\undefined\else
  \let\oldparagraph\paragraph
  \renewcommand{\paragraph}{
    \@ifstar
      \xxxParagraphStar
      \xxxParagraphNoStar
  }
  \newcommand{\xxxParagraphStar}[1]{\oldparagraph*{#1}\mbox{}}
  \newcommand{\xxxParagraphNoStar}[1]{\oldparagraph{#1}\mbox{}}
\fi
\ifx\subparagraph\undefined\else
  \let\oldsubparagraph\subparagraph
  \renewcommand{\subparagraph}{
    \@ifstar
      \xxxSubParagraphStar
      \xxxSubParagraphNoStar
  }
  \newcommand{\xxxSubParagraphStar}[1]{\oldsubparagraph*{#1}\mbox{}}
  \newcommand{\xxxSubParagraphNoStar}[1]{\oldsubparagraph{#1}\mbox{}}
\fi
\makeatother

\usepackage{longtable,booktabs,array}
\usepackage{calc} %
\usepackage{etoolbox}
\makeatletter
\patchcmd\longtable{\par}{\if@noskipsec\mbox{}\fi\par}{}{}
\makeatother
\IfFileExists{footnotehyper.sty}{\usepackage{footnotehyper}}{\usepackage{footnote}}
\makesavenoteenv{longtable}
\usepackage{graphicx}
\makeatletter
\newsavebox\pandoc@box
\newcommand*\pandocbounded[1]{%
  \sbox\pandoc@box{#1}%
  \Gscale@div\@tempa{\textheight}{\dimexpr\ht\pandoc@box+\dp\pandoc@box\relax}%
  \Gscale@div\@tempb{\linewidth}{\wd\pandoc@box}%
  \ifdim\@tempb\p@<\@tempa\p@\let\@tempa\@tempb\fi%
  \ifdim\@tempa\p@<\p@\scalebox{\@tempa}{\usebox\pandoc@box}%
  \else\usebox{\pandoc@box}%
  \fi%
}
\def\fps@figure{htbp}
\makeatother

\providecommand{\tightlist}{%
  \setlength{\itemsep}{0pt}\setlength{\parskip}{0pt}}

\usepackage[]{natbib}
\usepackage[dblblindworkshop,final]{neurips_2026}
\workshoptitle{Interpretability as a Science}

\AtBeginDocument{%
\author{%
  \parbox{\textwidth}{\centering
    \textbf{Anthony J. DeCostanzo}\textsuperscript{1,2}\hfill
    \textbf{Jeffrey Seely}\textsuperscript{3}\hfill
    \textbf{Lorenzo Fontolan}\textsuperscript{2}\\[3pt]
    \mdseries
    \textsuperscript{1}Monicly, Tokyo, Japan\\
    \textsuperscript{2}INMED, INSERM, Aix-Marseille University,\\
    Turing Centre for Living Systems, Marseille, France\\
    \textsuperscript{3}Sakana AI, Tokyo, Japan\\[2pt]
    {\small\texttt{anthony@monicly.com} $\cdot$ \texttt{anthony.decostanzo@univ-amu.fr}\\
    \texttt{jeffrey@sakana.ai} $\cdot$ \texttt{lorenzo.fontolan@inserm.fr}}
  }
}}
\makeatletter
\@ifpackageloaded{caption}{}{\usepackage{caption}}
\AtBeginDocument{%
\ifdefined\contentsname
  \renewcommand*\contentsname{Table of contents}
\else
  \newcommand\contentsname{Table of contents}
\fi
\ifdefined\listfigurename
  \renewcommand*\listfigurename{List of Figures}
\else
  \newcommand\listfigurename{List of Figures}
\fi
\ifdefined\listtablename
  \renewcommand*\listtablename{List of Tables}
\else
  \newcommand\listtablename{List of Tables}
\fi
\ifdefined\figurename
  \renewcommand*\figurename{Figure}
\else
  \newcommand\figurename{Figure}
\fi
\ifdefined\tablename
  \renewcommand*\tablename{Table}
\else
  \newcommand\tablename{Table}
\fi
}
\@ifpackageloaded{float}{}{\usepackage{float}}
\floatstyle{ruled}
\@ifundefined{c@chapter}{\newfloat{codelisting}{h}{lop}}{\newfloat{codelisting}{h}{lop}[chapter]}
\floatname{codelisting}{Listing}

\makeatother
\makeatletter
\@ifpackageloaded{caption}{}{\usepackage{caption}}
\@ifpackageloaded{subcaption}{}{\usepackage{subcaption}}
\makeatother
\usepackage{bookmark}
\IfFileExists{xurl.sty}{\usepackage{xurl}}{} %
\hypersetup{
  pdftitle={Distinguishing Public and Private Routes in Latent Planning},
  pdfauthor={Anthony J. DeCostanzo; Jeffrey Seely; Lorenzo Fontolan},
  pdfkeywords={mechanistic interpretability, latent planning, causal
mediation, feature circuits, cross-layer transcoders},
  colorlinks=true,
  linkcolor={blue},
  filecolor={Maroon},
  citecolor={Blue},
  urlcolor={Blue},
  pdfcreator={LaTeX via pandoc}}

\title{Distinguishing Public and Private Routes in Latent Planning}
\author{Anthony J. DeCostanzo \and Jeffrey Seely \and Lorenzo Fontolan}
\date{}
\begin{document}
\maketitle
\begin{abstract}
Interventions on a language model's internal state can change later
output by changing an intermediate token that the model then reads. A
future-token effect therefore does not establish that influence persists
internally after the intermediate token is fixed. We introduce a
six-cell intervention assay and a four-stage causal-validity ladder to
distinguish this public route from private influence that survives token
control. In occupation completion, planning nodes selected using
noun-related criteria without requiring an article effect in Qwen3
4B--14B act predominantly through the generated article: under a policy
conditioned on a/an, article-policy changes reproduce 82--94\% of their
pooled effect on the planned noun's first-token log probability. An
attribution-selected feature set in Gemma 3 270M provides an extreme
case: article replay reproduces the intervention's top noun on 20/20
held-out prompts, and restoring the baseline article rescues the
baseline noun on 20/20. Private influence remains available: targeted
patches move nouns with the article fixed in Gemma 3 270M--27B and Qwen3
8B--32B. A size-normalized assay finds greater private capacity at
larger sizes without a consistent decline in public share. In
constructed steering vectors, removing a small article-sensitive
component largely removes the public shift while preserving private
efficacy. Public effects factor into article-policy movement and the
difference between continuation branches, explaining amplification near
tested article decision boundaries. These results distinguish private
capacity from the route an intervention uses and motivate replay,
rescue, and fixed-output controls for claims about latent plans.
\end{abstract}

\section{Introduction}\label{introduction}

Language-model outputs are usually treated as readouts of internal
computation. In an autoregressive model they are also interventions on
the model's future: each sampled token is appended to context and
processed again. This feedback creates two causal routes from an
internal state to a later prediction. Influence can remain
\textbf{private}, propagated through contextual hidden state, or become
\textbf{public}, projected into a generated symbol and returned as a
high-leverage input. A later-token change observed under free generation
does not say which route carried it.

This ambiguity is acute in work on latent planning. Hanna and Ameisen
define it as an internal representation that both causes a specific
future token or concept and shapes preceding context to license it
\citep{hanna2026latent}. Those criteria do not distinguish whether the
future effect persists privately or is transmitted through the preceding
context the representation caused. Thus a rewrite from \texttt{a\ pilot}
to \texttt{an\ aviator} could reflect persistent noun control or a
closed loop in which changing \texttt{a} to \texttt{an} changes the next
prediction. Our question is not whether such a signal is causal, but how
its influence travels.

Prior planning work already forces intermediate tokens and replays
steered contexts \citep{hanna2026latent}. We develop a framework that
systematizes these controls with a decomposition, support checks and
route measurements. A six-cell assay crosses intervention off/on with
free generation, forced \texttt{a}, and forced \texttt{an}. It
decomposes the downstream probability-vector change into a component
reproduced by public-token substitution and a matched-token component
that persists privately. A four-stage \textbf{causal-validity ladder}
additionally requires that a candidate signal be locally causal, that
the mediator states induced by the intervention remain within the tested
mediator states for greedy trials, and that stochastic claims specify
the retained states they condition on, before interpreting the
transmission route.

The experiments separate the ways an intervention can reach a later
noun.

\begin{enumerate}
\def\labelenumi{\arabic{enumi}.}
\tightlist
\item
  \textbf{Planning features act mostly through the generated token.} In
  Gemma 3 270M, an attribution-selected sparse intervention produces a
  0.893-TV noun rewrite, of which 0.891 is reproduced by article
  substitution; only 0.028 TV remains with the treated article fixed.
  Article replay and rescue recover the corresponding top noun on every
  one of 20 held-out prompts. One of S1's four features carries this
  effect; because S1 was selected partly for its article effect, we
  repeat the assay on Hanna and Ameisen's noun-selected planning nodes
  in Qwen3, whose pooled first-token log-probability effect is also
  82--94\% public from 4B to 14B under the conditional \texttt{a/an}
  policy.
\item
  \textbf{Private target information remains causally effective.}
  Natural-state-derived residual patches move target nouns while article
  identity is fixed at Gemma 3 270M--27B and Qwen3 8B--32B. Public
  mediation is therefore not the only available route.
\item
  \textbf{Crossing the article boundary shifts intervention effects
  toward the public route.} In Gemma 3 1B, we compare same-article and
  cross-article targets within 14 occupation families, holding the
  definition, source word and prompt fixed. Cross-article targets shift
  influence toward the public route (13/14 families). Removing the
  component aligned with the article-logit gradient (4\% of the vector
  norm) largely removes this shift while preserving fixed-article noun
  effects. The separation extends to Gemma 3 270M--27B and Qwen3
  4B--32B, with a residual public part at 32B.
\item
  \textbf{Public effects have closed-loop gain.} The public effect is
  the product of the change in article probability and the difference
  between the two continuation distributions. At 270M, combining
  predicted article-margin movement with decoder sensitivity and that
  branch difference provides limited predictive validation for large
  article-policy changes at temperature 0.1, whereas attribution alone
  does not; S1's article feature dominates these large effects, and
  prediction among small effects remains weak.
\end{enumerate}

The resulting claim is not that hidden computation is absent, nor that
the model spontaneously chooses between two independent memories.
Rather, a generated token is a \textbf{lossy public projection} of
future-relevant state. Distinctions visible in that projection travel
publicly when an intervention moves the token; distinctions collapsed by
it stayed target-aligned through private context in our controlled
assays. Mechanistic claims about future tokens must therefore identify
both \textbf{routing}---where the causal influence travels---and
\textbf{gain}---how the decoding loop amplifies it.

This extends prior distinctions between decodable and causally used
planning signals \citep{ma2026plan}, and complements work showing that
hidden state beneath fixed visible scratchpad tokens can matter
\citep{shih2026registers}. Causal mediation in language models is
established \citep{vig2020mediation}, including mediation through
generated reasoning steps \citep{paul2024reasoning}. Our contribution is
to turn it into an operational validity standard for internal
mechanistic interventions and to show public dominance, private
persistence, and the condition for public routing within one controlled
setting. Transmission route is orthogonal to functional interpretation:
a state may satisfy a latent-planning definition while its future effect
is public, private, or hybrid.

\section{Public projection and private
persistence}\label{public-projection-and-private-persistence}

\begin{figure}

\centering{

\includegraphics[width=0.98\linewidth,height=\textheight,keepaspectratio]{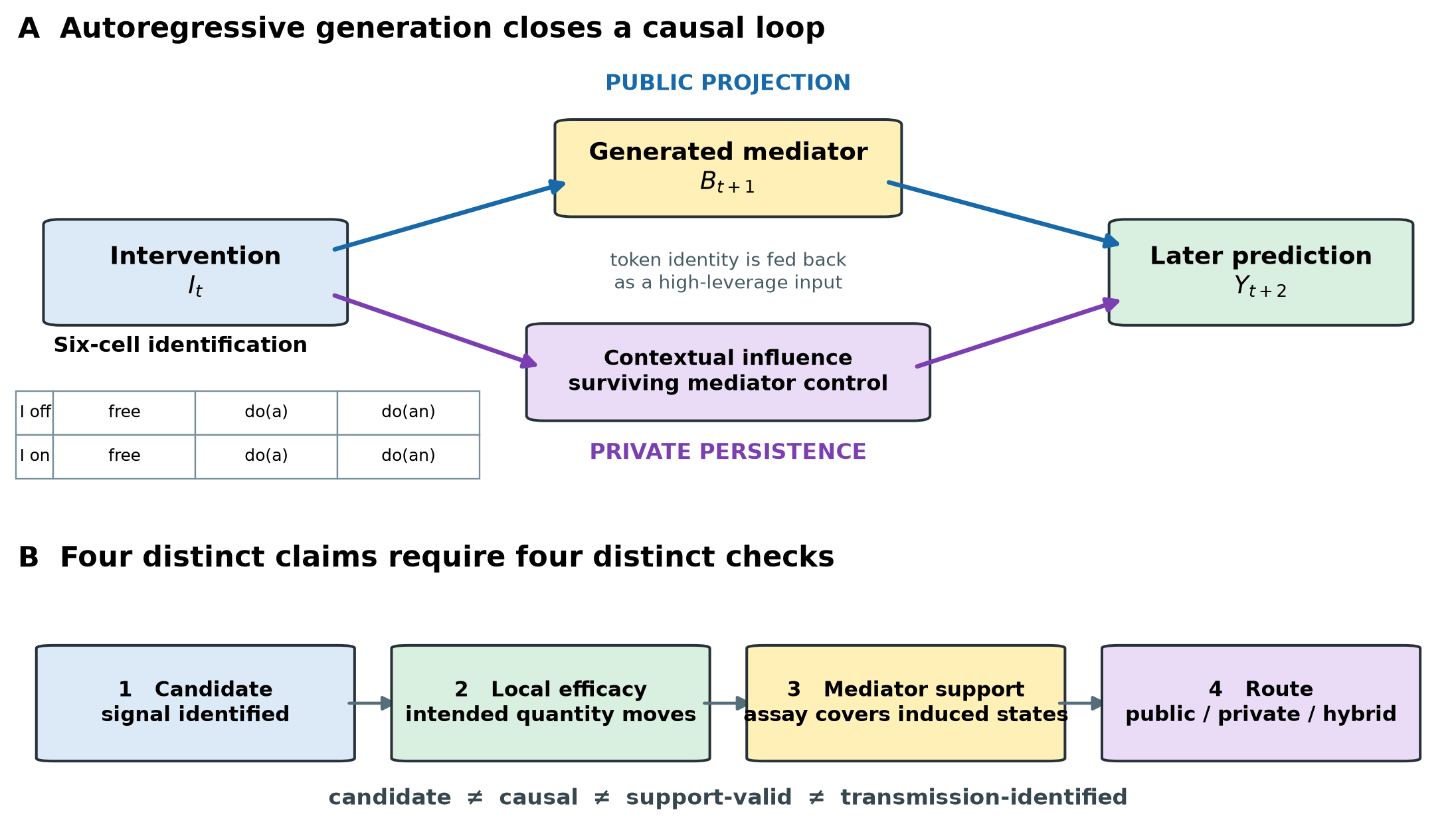}

}

\caption{\label{fig-schematic}Autoregressive feedback and the
causal-validity ladder. A: an upstream intervention can affect a later
prediction through public mediator identity or private contextual state.
Fixing or replaying the mediator separates the routes. B: candidate
identification, local efficacy, mediator-support validity, and route
identification are distinct claims.}

\end{figure}

Let \(X\) end immediately before a generated mediator, let
\(B\in\{\texttt{a},\texttt{an}\}\) be its public token identity, and let
\(Y\) be the next-token distribution over the first noun token. An
internal intervention \(I\) acts at the last position of \(X\). During
noun prediction, we reapply it at that original prefix position on each
full-sequence forward. Its effect can reach \(Y\) through two paths
(Figure~\ref{fig-schematic} A): by changing \(B\), which is appended and
re-embedded, or by changing contextual state available after \(B\) is
fixed. We call these public projection and private persistence. The
names refer to experimentally separable routes, not independent
registers or claims about semantic encoding.

We use \emph{projection} in the functional sense of a discrete public
readout, not to imply a linear projection operator. The private branch
denotes contextual influence from the earlier intervention that survives
mediator control; it does not posit or localize a single hidden register
beneath the generated article.

\subsection{Six cells identify
transmission}\label{six-cells-identify-transmission}

For every prompt we evaluate

\[
I\in\{0,1\}\times
B\in\{\text{free},\operatorname{do}(\texttt{a}),
\operatorname{do}(\texttt{an})\}.
\]

Free generation is a policy rather than a third assigned value of \(B\).
Let \(B_0,B_1\) denote the greedy articles under intervention off/on and
let \(Y(i,b)\) be the noun distribution. Define

\[
\begin{aligned}
E_{\rm total}&=Y(1,B_1)-Y(0,B_0),\\
E_{\rm public}&=Y(0,B_1)-Y(0,B_0),\\
E_{\rm private}&=Y(1,B_1)-Y(0,B_1).
\end{aligned}
\]

These are full probability vectors and satisfy
\(E_{\rm total}=E_{\rm public}+E_{\rm private}\) by construction. Their
total-variation norms are not additive, so we report each norm, vector
alignment, and numerical reconstruction rather than a scalar ``percent
mediated.'' \(E_{\rm public}\) is a treated-token replay contrast.
\(E_{\rm private}\) is what remains under the fixed treated article,
rather than the untreated mediator of the usual natural direct effect
\citep{pearl2001direct}. We also measure the matched contrast under the
other article.

For a stochastic policy conditioned on retained mediator states
\(\mathcal B\),

\[
E_{\rm public}=\sum_{b\in\mathcal B}
[q_1(b)-q_0(b)]Y(0,b),\qquad q_i(b)=P(B=b\mid I=i, B\in\mathcal B).
\]

Here \(\mathcal B=\{\texttt{a},\texttt{an}\}\); omitted token branches
are not decomposed. Appendix A.2 gives the private term and the scalar
log-probability contrasts used for public shares, taking the log after
mixing the branches.

For the binary article policy this becomes

\[
E_{\rm public}=(q_1-q_0)(Y_{an}-Y_a),\qquad
TV(E_{\rm public})=|q_1-q_0|TV(Y_{an},Y_a). \tag{1}
\]

Here \(q_i=q_i(\texttt{an})\) and \(Y_b=Y(0,b)\). Equation 1 is an
algebraic identity: the public effect depends on how much the article
probability changes and how different the two untreated noun
distributions are. We call the latter difference continuation-branch
leverage.

\subsection{A causal-validity ladder}\label{a-causal-validity-ladder}

A downstream change supports a route claim only after four checks
(Figure~\ref{fig-schematic} B):

\begin{enumerate}
\def\labelenumi{\arabic{enumi}.}
\tightlist
\item
  \textbf{Candidate signal identified.} A probe, attribution graph,
  sparse feature, or residual contrast nominates a signal; these are not
  equivalent claims that a semantic representation exists.
\item
  \textbf{Locally causal.} The intervention moves the quantity it was
  selected to affect on held-out examples.
\item
  \textbf{Mediator-support valid.} In greedy trials, the selected token
  must remain among the tested states. If \texttt{called} outranks both
  articles, a binary \texttt{a/an} assay cannot account for that trial.
  Stochastic results instead condition on \texttt{a/an}; high retained
  probability mass does not make them an unrestricted decomposition.
\item
  \textbf{Transmission identified.} Within the stated mediator scope,
  the free/fixed assay distinguishes public, private, hybrid, and
  negligible effects.
\end{enumerate}

\textbf{A worked failure case.} Three sparse-feature intervention
configurations in Gemma 3 1B illustrate these separate checks. The four
initially selected features barely move the article preference. A
stronger 24-feature intervention increases that movement, but often
makes \texttt{called} more likely than either \texttt{a} or \texttt{an},
putting the leading prediction outside the binary assay's scope. A
single-feature intervention selected to preserve article support
produces only small public and private effects. Free generation alone
would conflate these outcomes (full table in the appendix). They
illustrate assay validity rather than a change in sparse planning
mechanisms with model size.

This ladder extends the established separation of decodability from
causal use \citep{ma2026plan} by making intervention validity and
downstream route identification explicit. It also aligns activation
patching, sparse steering, and causal scrubbing with a common
causal-abstraction view
\citep{geiger2025abstraction, chan2022scrubbing}, complementing calls to
match mechanistic evaluations to explicitly specified causal mediators
\citep{mueller2026mediator}.

\subsection{Mediator-relative
distinguishability}\label{mediator-relative-distinguishability}

Let \(m(y)\) be the public mediator licensed by lexical outcome \(y\),
and define \(y_1\sim_m y_2\) when \(m(y_1)=m(y_2)\). \texttt{Teacher}
and \texttt{educator} lie in different article classes (\texttt{a}
versus \texttt{an}), whereas \texttt{doctor} and \texttt{physician} lie
in the same class (\texttt{a}). A cross-class distinction is visible in
article identity; a within-class distinction is collapsed by it. This
motivates a causal prediction: when two valid lexical alternatives cross
mediator classes, an intervention can recruit a public relay; when they
remain in one class, token identity cannot distinguish them, so little
target-specific public influence is expected (though not guaranteed: the
two words can respond differently to the article), while fixed-article
effects identify influence that survives privately. This is a
mediator-relative routing hypothesis, not a general bit-capacity law.

\section{Experimental design}\label{experimental-design}

\subsection{Models, prompts, and
inference}\label{models-prompts-and-inference}

We study Gemma 3 270M--27B \citep{gemma3} and Qwen3 0.6B--32B
\citep{qwen3}. Sparse Gemma experiments use 270M/1B pretrained models
and matching Gemma Scope 2 affine cross-layer transcoders
\citep{gemmascope2}, building on transcoder feature-circuit methods
\citep{dunefsky2024transcoders, ameisen2025attribution}, through
\texttt{circuit-tracer} \citep{hanna2025circuittracer} and NNsight
\citep{fiotto2025nnsight}. The primary prompts and occupation
definitions follow the released materials of \emph{Latent Planning
Emerges with Scale} \citep{hanna2026latent}; synonym families are
screened from the same occupation domain. Appendix A.1 records model,
dictionary, and package snapshots and maps each claim to its frozen
configuration and machine-readable result artifact.

Unless stated otherwise, we recompute the full prompt with caching
disabled, use bfloat16 model inference, and measure full-vocabulary
next-token distributions. Sparse interventions multiply prompt-specific
feature activations at the pre-article position and add the decoded
change to native MLP outputs (Appendix A.2). Residual interventions add
a source-to-target direction at a specified decoder layer. Development
prompts select features, layers, or strengths; headline estimates use
disjoint held-out prompts or leave-one-semantic-family-out selection,
except for the matched-triad screen described below. Unless otherwise
specified, intervals are 10,000-sample prompt- or family-bootstrap 95\%
intervals. Exact paired sign and sign-flip tests, or independent-group
label permutations, are used where family counts permit.

\subsection{Public endpoint: the sparse S1
intervention}\label{public-endpoint-the-sparse-s1-intervention}

At 270M, attribution graphs on eight selection occupations nominate four
S1 features with positive article and future-noun paths. The feature set
is frozen before evaluation on 20 held-out occupations and amplified
\(5\times\). We run the six cells, then two direct falsification tests:
\textbf{phenocopy}, which replays the treated article with S1 off, and
\textbf{rescue}, which restores the baseline article while S1 remains
on. A prompt-aligned binary search brackets each article argmax
transition and compares free and fixed-article noun distributions over
the same gain interval. Float32 final-head and stochastic-policy audits
test whether the conclusion depends on bfloat16 logits or greedy
decoding.

\subsection{Private-route references}\label{private-route-references}

To establish that later nouns remain sensitive to upstream state after
article identity is fixed, we patch natural-state-derived residual
directions at the pre-article position. Source and target states come
from occupation descriptions that do not name the tested noun. A pooled
development sweep selects a layer; held-out target patches are compared
with wrong-target, sign-reversed, and matched-norm random controls. We
run the same normalized construction at 270M and 1B. These are
target-directed full-residual capacity interventions, not a claim that
the sparse S1 features naturally carry the same state.

\subsection{Neutral synonym routing
assay}\label{neutral-synonym-routing-assay}

The mediator-relative test uses six cross-article and eight
within-article occupation-synonym families. For example,
\texttt{teacher}/\texttt{educator} cross article classes, whereas
\texttt{doctor}/\texttt{physician} do not. Both alternatives correctly
answer one occupational definition. The evaluated prompt contains an
unrelated occupation-format demonstration followed by the neutral
definition; it contains neither tested synonym nor a first-letter
instruction. Explicit donor prompts name each source or target word and
define

\[
\delta=h_{\rm target}^{(\ell)}-h_{\rm source}^{(\ell)},\qquad
h_{\rm eval}^{(\ell)}\leftarrow h_{\rm eval}^{(\ell)}+s\delta.
\]

Leave-one-family-out selection chooses decoder-block output index 17 in
every fold (zero-based, among 26 blocks). The primary setting uses the
unscaled donor difference (\(s=1\)) and article-policy temperature
\(\tau=1\), with \(s\in\{0.5,1,1.5\}\) and \(\tau\in\{0.1,0.25,0.5,1\}\)
as robustness checks. Before route inference we require positive
held-out target-minus-source movement and high retained \texttt{a/an}
policy mass. Controls use a wrong target and the reversed direction.

For each family we project public and private probability vectors onto
the intended target-minus-source contrast. Let \(P\) and \(H\) denote
the signed public and fixed-token private effects on target-minus-source
probability, respectively, and define route contrast \(R=P-H\). Crossing
the article boundary should shift \(R\) toward the public route relative
to within-class targets. The interaction compares the two groups, while
exact within-family sign flips test each simple effect separately.

Before any model or route measurement, we semantically curated and froze
22 candidate triads whose three words were intended as valid
alternatives for one definition. The matched-triad test holds semantic
family, definition, source word, source donor, and evaluated prompt
fixed while comparing one same-article and one cross-article target.
Eligibility requires single-token words, positive target-minus-source
movement with the target's article fixed, and retained article support
in both arms. The screen does not use the public/private contrast, but
it does condition on fixed-article efficacy, measured on the same
prompts used for route estimation; there is no separate screening split.
The prespecified paired estimand is \(R_{\rm cross}-R_{\rm within}\),
tested by a paired semantic-family bootstrap, an exact one-sided
binomial sign test, and an exact paired sign-flip randomization test.
Fourteen of 22 frozen candidate triads pass the screen, exceeding the
prespecified minimum of eight. The result therefore applies to these
admitted interventions and occupation families.

\subsection{Closed-loop gain
prediction}\label{closed-loop-gain-prediction}

For 32 sparse features selected on disjoint occupations, attribution is
calibrated to intervention-induced article-margin movement. Equation 1
then combines predicted movement with intervention-off decoder
susceptibility and fixed-branch continuation leverage. We compare
constant, attribution-only, susceptibility-only, leverage-only,
activation-magnitude, and constant-shift baselines. Combined
feature-and-prompt holdout excludes both identities from the calibration
fold while permitting intervention-off quantities for the held-out
prompt. A measured-margin version is reported only as an accounting
oracle.

\section{Two causal endpoints: public relay and private
persistence}\label{two-causal-endpoints-public-relay-and-private-persistence}

\subsection{S1's future-noun effect is predominantly
public}\label{s1s-future-noun-effect-is-predominantly-public}

At \(5\times\), S1 changes the free article from \texttt{a} to
\texttt{an} on 19/20 held-out prompts and changes the top noun on the
same 19. Across all 20 prompts, total noun-distribution change is 0.893
TV. Replaying the treated article with the intervention off produces
0.891 TV in the same direction; the effect remaining with the
intervention's article held fixed is \(0.028\ [0.021,0.035]\). The
vector decomposition is reconstructed to within \(10^{-7}\). Thus the
large noun rewrite is almost entirely reproduced by substituting the
article token.

\begin{figure}

\centering{

\includegraphics[width=0.98\linewidth,height=\textheight,keepaspectratio]{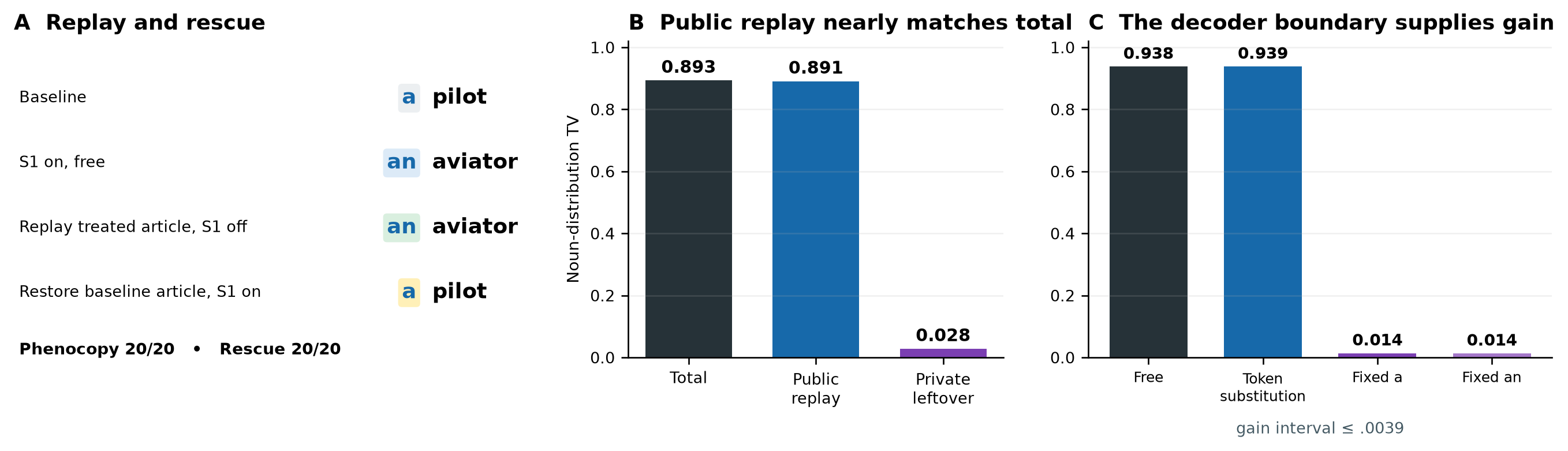}

}

\caption{\label{fig-s1}The sparse S1 intervention is strongly
public-dominant. A: treated-article replay phenocopies the noun and
baseline-article restoration rescues it. B: public token substitution
reproduces almost all free-path change; TV magnitudes are shown
separately and are not additive. C: around each prompt's article
boundary (19 bracketed prompts; A and B use all 20), the free noun
distribution jumps while fixed-article paths barely move.}

\end{figure}

The top-noun replay and rescue checks are even more direct
(Figure~\ref{fig-s1} A). Treated-article replay recreates the S1-on top
noun on 20/20 prompts. Restoring the baseline article while leaving S1
active restores the baseline top noun on 20/20 prompts. Phenocopy and
rescue residual TVs are only 0.028 and 0.030. The \texttt{pilot} example
therefore reads as a causal sequence: S1 changes \texttt{a} to
\texttt{an}; \texttt{an} licenses the \texttt{aviator} continuation;
returning \texttt{a} restores \texttt{pilot}.

Across prompts, the vector decomposition confirms that this is not
merely a top-token coincidence: public substitution reproduces nearly
all of the total noun-distribution movement, whereas the matched
fixed-token residual is small (Figure~\ref{fig-s1} B).

The large change occurs when the highest-probability article switches.
On 19 prompts, intervention multipliers differing by at most 0.0039
select different articles. The free-path noun distribution moves 0.938
TV and article substitution alone moves 0.939, with vector cosine
0.9998. Over that same interval, fixed \texttt{a} and fixed \texttt{an}
distributions each move only 0.014 TV (Figure~\ref{fig-s1} C). A 16-fold
tighter float32-head search yields the same qualitative result, showing
that coarse bfloat16 logit levels are not the mechanism. Exact
two-article mixtures from \(\tau=0.1\) to 1 replace the greedy
discontinuity with graded public influence, but the policy component
remains aligned with the total.

Thus S1 reproduces the causal pattern motivating latent-planning
analyses: an intervention before the article affects both the article
and a future noun. A frozen-artifact audit confirms that all four
features are active pre-article and have positive direct attribution to
the intended future noun on all eight selection prompts. Because the
features recur across nouns and selection also required article
influence, S1 is not independently identified as a noun-specific
semantic planning representation. One feature, L13/F10231 (the largest
article attribution, weak noun attribution), alone at \(5\times\)
reproduces the four-feature totals within 0.010 TV per prompt. Our
result concerns transmission: its large free-generation noun effect
travels primarily through the article, not through comparably large
fixed-token persistence; Section~\ref{sec-public-route} tests
noun-selected features without requiring an article effect.

\subsection{Target information can remain privately
effective}\label{target-information-can-remain-privately-effective}

The S1 result could still suggest that this task is fundamentally
public: perhaps once the article is fixed, upstream state has little
remaining control over the noun. We therefore ask the complementary
question directly. Holding article identity fixed, can target-specific
state at the pre-article position still alter the later lexical
prediction? It can. A full-residual patch at the inserted article
position first shows that changing hidden state there can move the noun:
on held-out same-article pairs, a target residual patch changes the
target-minus-source noun logit by \(6.44\ [4.19,10.06]\), versus 0.14
for matched-norm random directions.

More conservative natural-state-derived directions provide the primary
private evidence. At 270M with the unscaled donor difference (\(s=1\)),
fixed-article target-minus-source movement is \(0.77\ [0.47,1.13]\)
logits for 12 cross-class pairs and \(0.96\ [0.67,1.27]\) for 12
within-class pairs. Wrong-target effects are 0.15 and 0.13; sign
reversal moves the contrast in the opposite direction. The greedy
article changes on 0/24 pairs, so the target-directed noun movement
cannot be attributed to greedy article switching. Under \(\tau=0.1\),
public TV is 0.002 or less while private TV is 0.043--0.064, depending
on condition. At \(\tau=1\), a graded public component also appears, so
these patches are private-dominant at low temperature rather than
exclusively private under every policy.

\begin{figure}

\centering{

\includegraphics[width=0.94\linewidth,height=\textheight,keepaspectratio]{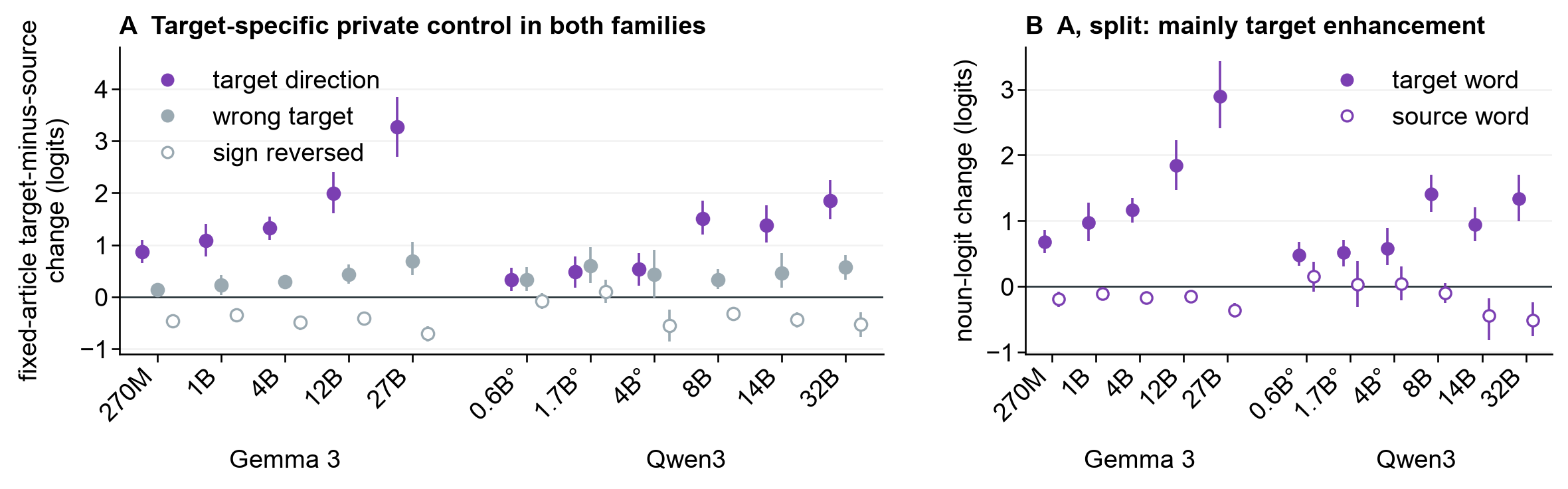}

}

\caption{\label{fig-private}Target-specific private causal control. A:
with article identity fixed, natural-state-derived target directions
shift the target-minus-source noun contrast more than wrong-target and
sign-reversed controls in both families (°: target not above every
control, including five unplotted random directions). B: the same target
effect split into the target word's and the source word's logit change
(A = target \(-\) source): mostly target enhancement. Means and 95\%
intervals over 24 pairs, in raw logits. These targeted patches establish
private-route capacity, not a spontaneous carrier switch.}

\end{figure}

The target direction shifts the later noun substantially more than the
wrong-target or sign-reversed controls (Figure~\ref{fig-private} A), and
the movement arises primarily by enhancing the intended target rather
than merely suppressing the source (Figure~\ref{fig-private} B). The
same procedure replicates it in Gemma 3 4B--27B and Qwen3 8B--32B, but
not in Qwen3 0.6B--4B (Section~\ref{sec-app-camera}). These raw-logit
comparisons establish capacity, but do not identify how it changes with
size because logit scales, patch norms and selected layers differ. A
separate normalized assay patches one pre-article state at eight fixed
relative depths and measures the fraction of the natural fixed-article
noun contrast transferred. It finds greater private capacity at larger
sizes, especially Gemma 3 27B, without a consistent decline in public
share (Section~\ref{sec-app-scaling}). This is not monotonic growth at
every size or evidence of greater natural use. Together with target,
wrong-target, reverse, and random controls, the result establishes a
second causal endpoint: target-relevant upstream state can affect the
noun while visible article identity is held constant. S1 and the
residual patches need not implement the same mechanism; they demonstrate
that both routes are available in the tested models and occupation task.

\section{When is the public route used?}\label{sec-public-route}

The two endpoints leave a deeper question. A private route is available
(Figure~\ref{fig-private}), yet S1's effect travels through the article.
Is that a property of S1, which was selected partly for its article
effect, or of how the model uses its own planning state? And what
recruits the public route?

\begin{figure}

\centering{

\includegraphics[width=1\linewidth,height=\textheight,keepaspectratio]{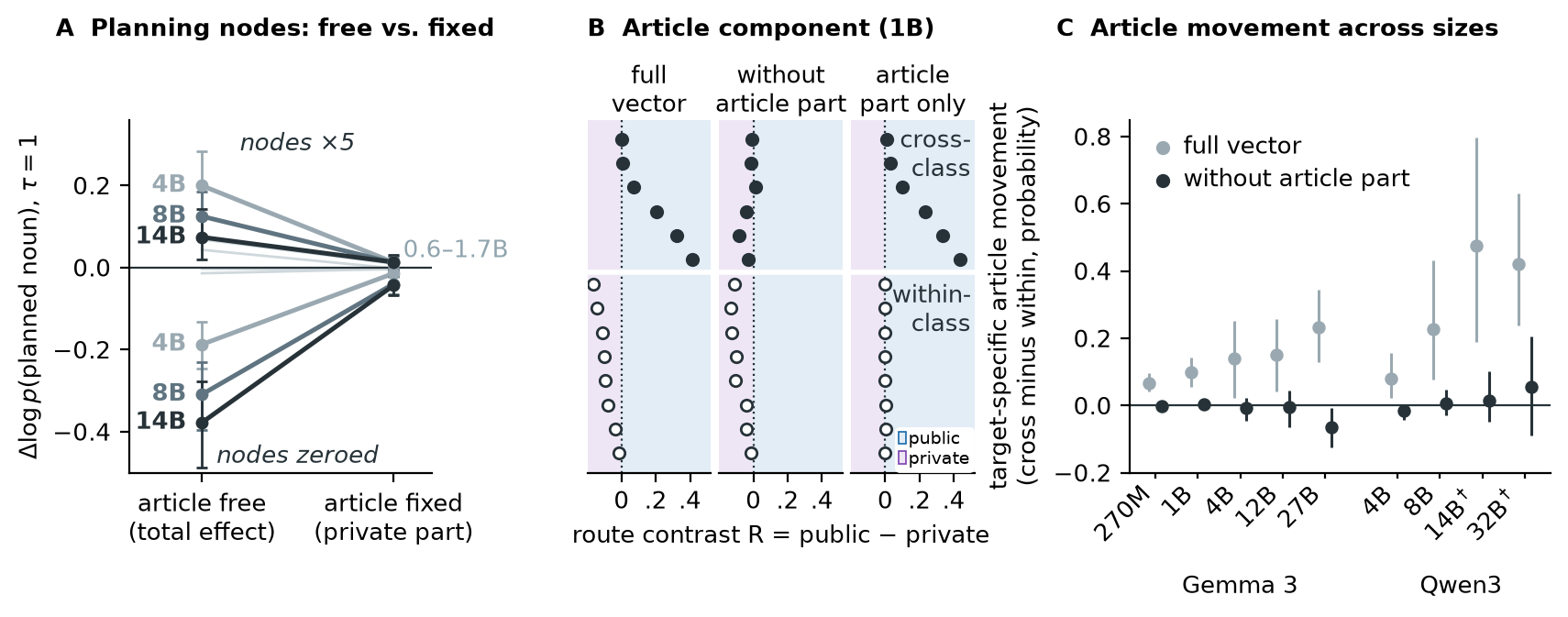}

}

\caption{\label{fig-routing}When is the public route used? A: Hanna and
Ameisen's noun-selected planning nodes in Qwen3, \(5\times\) (up) or
zeroed (down): change in the planned noun's first-token log probability
at \(\tau=1\), conditional on \texttt{a/an}, with the article free and
held fixed, one line per size; means and 95\% intervals. B: Gemma 3 1B
independent families: \(R=P-H\) for the full vector, without its
article-logit component (``article part'', 4\% of its norm), and that
part alone. C: every testable size: change in the target article's
probability, cross- minus within-class, with and without the article
part (\(\dagger\): private-route layer; post hoc,
Section~\ref{sec-app-camera}).}

\end{figure}%

\textbf{Planning-node effects are predominantly public.} Hanna and
Ameisen's Qwen3 planning-node rule uses noun-related feature-card
criteria without requiring an article effect \citep{hanna2026latent}. We
implement that rule, rather than rank features by noun attribution
(details in Section~\ref{sec-app-camera}). Per-prompt node counts match
on 79--99\% of 349 prompts; the release provides counts only, so this
does not establish identical node sets. We run the six-cell assay at
every size with released transcoders (Figure~\ref{fig-routing} A). From
4B to 14B, where the authors report planning, the nodes move the planned
noun in both directions. Under the primary \(\tau=1\) policy conditioned
on \texttt{a/an}, pooled public-share point estimates are 82--94\% of
the effect on the planned noun's first-token log probability (4B,
\(5\times\): public \(0.187\ [0.112,0.269]\), private
\(0.012\ [0.000,0.024]\); 14B, zeroed: public
\(-0.334\ [-0.438,-0.240]\), private \(-0.044\ [-0.069,-0.021]\)). The
private part is small but not zero when the nodes are zeroed.
Intervening on three nodes per prompt preserves public predominance. The
result is heterogeneous: on 71 low-baseline 14B prompts, zeroing gives
comparable public and private effects (\(-0.134\), \(-0.120\)). The 14B
\(5\times\) share is imprecise (95\% interval 44--116\%) and falls to
70\% when both arms retain at least 0.85 article mass
(Section~\ref{sec-app-camera}). Public predominance is a pooled result,
strongest where the article constrains the noun.

\textbf{Matched occupation families reveal a public--private route
shift.} In a Gemma 3 1B synonym assay whose prompts name neither tested
word, both lexical alternatives remain correct, and article identity
either distinguishes them (cross-class: \texttt{teacher} \(\to\)
\texttt{educator}) or not (within-class: \texttt{teacher} \(\to\)
\texttt{tutor}). All 14 independent-family directions move the intended
noun contrast on held-out prompts, and article probability mass stays
above 0.85. This supports the conditional binary assay; it does not
cover omitted token branches. In a matched assay holding semantic
family, prompt, source word and source state fixed, crossing the article
boundary shifts the route contrast \(R=P-H\) toward the public route by
\(0.120\ [0.078,0.161]\) (13/14 families). Thus, under these constructed
interventions, changing which noun was favored shifted influence toward
public mediation more strongly when the alternatives required different
articles.

But the donor directions are read where the model predicts the article,
so they can carry the article decision itself. Projecting out the
article-logit gradient, about 4\% of the vector's norm, reduces the
shift (\(0.018\ [-0.000,0.038]\), 8/14) and the cross-minus-within
change in target-article probability (\(+0.099\to+0.002\)), while
private, fixed-article noun-logit effects are nearly unchanged
(\(0.35/0.42\to0.34/0.40\), cross/within); that component alone restores
the shift (\(0.100\ [0.059,0.142]\)) with only small fixed-article
noun-logit effects (0.022/0.004, cross/within; both intervals include
zero). The independent-family assay agrees (Figure~\ref{fig-routing} B):
\(0.264\ [0.137,0.399]\) falls to \(0.057\ [0.017,0.093]\), and only 1/6
cross-class families remains public-dominant.

These interventions separate article-policy movement from fixed-article
noun effects; they do not establish distinct semantic representations
for the word and article. Because the gradient includes all later
layers, the projection removes first-order article movement by
construction, so it cannot test whether the model would derive the
article from the word.

\textbf{The separation extends across sizes.} We ran the frozen matched
assay at every size where its screen admits eight triads: Gemma 3
270M--27B and Qwen3 4B--32B. Relative to within-class families, the full
vector raises the target article's probability by 0.07 to 0.48 and the
vector without its article component by \(-0.06\) to \(+0.06\)
(Figure~\ref{fig-routing} C), while private efficacy persists. Only
Qwen3-32B keeps a small public part after removal (public contribution
to the target-minus-source noun-probability contrast
\(0.095\ [0.023,0.185]\), distinct from Figure 4C's article-probability
change; Section~\ref{sec-app-camera}).

The result supports a precise causal statement. A generated token is a
lossy public projection of future-relevant state: in our assays, a
distinction the article collapses persisted privately. Whether a
distinction the article \emph{can} express travels publicly depends on
whether the intervention moves the article. Features selected for
planning do, and their effects are mostly public; a constructed lexical
direction without its article component stays mostly private from 270M
to 32B in both families. We make no claim of a sparse routing
controller.

\textbf{How much does the public route amplify?} Once an intervention
moves the article, Equation 1 sizes its consequence: local pressure
changes a decoder policy, and continuation leverage determines the
downstream effect. Across 32 held-out 270M features, attribution
moderately predicts local margin movement (\(\rho=0.530\)). At
article-policy temperature \(\tau=0.1\), attribution alone fails to
predict public TV, whereas combining calibrated local pressure with the
untreated decoder's sensitivity and continuation-branch difference
predicts large public effects (aggregate \(R^2=0.840\); mean training
leverage gives 0.827). Attribution alone does have positive
\(R^2=0.395\) at \(\tau=1\). S1's article feature L13/F10231 enters 19
of the 24 high-effect cells; without it, held-out \(R^2\) falls to
0.276, still above all six baselines. Prediction among small effects is
weak and crossed feature--prompt uncertainty is wide \([-0.293,0.986]\)
(Figure~\ref{fig-gain}). We therefore claim limited exploratory
prediction in a mechanistically coherent 270M high-gain regime, not a
universal predictor; full diagnostics are in Figure~\ref{fig-app-gain}
and Figure~\ref{fig-app-gain-tail}.

\section{Discussion}\label{discussion}

The experiments support a two-part account of autoregressive causal
organization.

\textbf{Capacity is not use.} A public token does not expose the model's
entire future-relevant state. It projects that state into one vocabulary
item, which may preserve a target distinction---as \texttt{a/an} does
for consonant- versus vowel-initial alternatives---or collapse it. With
the token fixed, the state can still carry the target: the private route
has capacity in every Gemma 3 size and in Qwen3 from 8B. Yet the model's
own planning features act mostly through the token, and a constructed
direction recruits the public route through its article component.
Whether models derive the article from a lexical plan remains open: our
projection removes first-order article movement by construction.

\textbf{Public routing has closed-loop gain.} Once an intervention moves
mediator policy, the written token is fed back through the model. Its
effect is amplified when the decoder is near a policy boundary and the
continuation branches have high leverage. S1 provides a high-gain,
public-dominant case: a small change in intervention strength near the
article-policy boundary changes the public action, which selects almost
disjoint noun distributions. The large behavioral rewrite arises from
changing the article and then reading it; the effect remaining with the
article fixed is much smaller.

These principles reconcile results that otherwise appear contradictory.
The S1 intervention can be selected by future-noun attribution yet
transmit its downstream effect almost entirely through the article.
Natural residual state can also influence a later noun under that same
fixed article. And a constructed lexical direction becomes
public-dominant through its article component, whereas its private
effect does not depend on it. Candidate content, local causal action,
route, and behavioral magnitude are different questions.

This perspective sharpens mechanistic claims about planning,
chain-of-thought, tool calls, delimiters, and scratchpads. Route
describes transmission rather than cognitive function: a representation
satisfying a latent-planning criterion can still affect a future token
through a generated intermediate. An output token may be evidence of an
upstream computation, a causal action, or both. If an intervention
changes a later answer, replaying its intermediate output tests whether
the output phenocopies the effect; restoring the baseline output tests
whether it rescues behavior; fixed-output cells distinguish that public
realization from influence that persists after the output is fixed. For
larger mediator vocabularies, the same policy-weighted decomposition
applies over the retained tokens.

Our use of ``public'' and ``private'' is functional. Public state is
readable from generated token identity and re-enters through the
ordinary input channel. Private state is upstream contextual influence
that remains after that identity is controlled. We do not localize a
distinct hidden register, claim that the two routes are independent, or
infer why the model computed the state. Indeed, public and private
interventions interact, and fixed-token persistence may be distributed
across attention paths.

\textbf{Relation to prior work.} The closest planning work already
forces intermediate tokens and replays steered contexts
\citep{hanna2026latent}, distinguishes decodability from causal use
\citep{ma2026plan}, and demonstrates hidden influence beneath fixed
scratchpad text \citep{shih2026registers}. The present study combines a
probability-vector decomposition, mediator-support checks, a test of
when the public route is recruited, and a closed-loop gain account with
limited predictive validation. Its methodological implication is simple:
a future-token effect is not yet a future-state mechanism. One must show
that the intervention works locally, that the mediator estimand remains
valid, and how the closed loop transmits and amplifies the effect.

\section{Limitations}\label{limitations}

The sparse public-relay result concerns one Gemma 3 270M feature set,
dictionary, and mediator. S1 is amplified \(5\times\) and was not
independently selected as a noun-specific semantic planning
representation under Hanna and Ameisen's criterion; we identify its
route, not a unique natural ontology.

Full-residual assays establish causal capacity, not its natural use by
sparse features. The normalized scaling assay finds greater capacity at
larger sizes, but not monotonic growth at every size or a causal effect
of parameter count isolated from architecture and training. Explicit
synonym donors test routing, not spontaneous plan formation, and
removing the article component removes only its first-order direction.
The planning-node result rests on Hanna and Ameisen's selection and
transcoders, which are released for Qwen3 only. Neither result
establishes a routing controller or universality across models and
mediators.

Greedy results use the argmax article; stochastic results use exact
mixtures conditional on \texttt{a/an}, not unrestricted sampling; the
binary estimand requires retained article support. The gain identity is
algebraic: its 270M validation identifies the high-gain regime, but
small-effect ranking, crossed feature--prompt precision, and 1B transfer
are weak. Intervals describe finite prompt, feature, or family sets, not
a task population.

\section{Conclusion}\label{conclusion}

Replay, rescue and fixed-token cells separate an intervention's public
route, through tokens the model generates and reads, from its private
route, through state that persists when those tokens are fixed; the
validity ladder states when the separation is interpretable.

In both model families, the feature-level interventions we tested act
mostly through the generated article. In Gemma 3 270M, article replay
reproduces the S1 rewrite and restoring the article reverses it on 20/20
prompts; in Qwen3 4B--14B, planning nodes selected on noun-related
criteria act 82--94\% through the induced article. Private capacity is
nevertheless present in both families: fixed-article patches move the
noun in Gemma 3 270M--27B and Qwen3 8B--32B, and, normalized for size,
this capacity is greater in larger models without a consistent decline
in public share. Capacity and use therefore come apart: models that can
carry a distinction privately still route these interventions through
the token they write. In matched occupation families, crossing the
article boundary shifts effects toward public mediation (Gemma 3 1B,
13/14 families), and article and noun effects separate from Gemma 3 270M
to 27B and Qwen3 4B to 32B; the shift rides on a small article-aligned
component. Public effects scale with article-policy movement and are
amplified near decision boundaries.

A future-token effect, however large, is therefore not by itself
evidence of a persistent internal plan; replay, rescue and fixed-token
controls are inexpensive, and claims about latent plans and steering
should report them. Every generated token adds a public route, making
multi-token reasoning traces the natural next test, with richer
mediators and a direct test of whether models derive token decisions
from lexical plans.

\section*{References}\label{references}
\addcontentsline{toc}{section}{References}

\renewcommand{\bibsection}{}
\bibliography{references.bib}

\appendix

\setcounter{figure}{0}
\renewcommand{\thefigure}{A\arabic{figure}}

\section{Supplementary methods and
results}\label{supplementary-methods-and-results}

\subsection{Reproducibility}\label{reproducibility}

The numbers and figures in this paper are computed from saved experiment
outputs. For every experiment we keep its frozen configuration and
materials, per-item result rows, and the analysis and plotting scripts
that regenerate its figures from those rows. These will be released in a
public repository, with the link on the paper's OpenReview page; its
documentation maps each claim and figure to its data and script.

Configurations, run metadata and summary JSON files jointly record model
identifiers, sample sizes, interval methods and primary settings. The
270M model snapshot is
\texttt{9b0cfec892e2bc2afd938c98eabe4e4a7b1e0ca1}; the affine Gemma
Scope 2 dictionary snapshot is
\texttt{b218cd5d69dc2fa71cff448b68d625e6c9702d49} with configuration
\texttt{width\_262k\_l0\_medium\_affine}. Discussed decoder/encoder
vectors and selection metadata are archived with the released code.
Experiments ran on two Apple silicon workstations, with no external GPU
or cluster compute: an M1 with 16 GB of memory for the original
experiments, and an M4 Max with 128 GB (MPS, bfloat16) for models of 4B
parameters and above. Recorded runs total about 20 workstation-hours, a
lower bound because some early exploratory runs were not timed.

The frozen S1 audit checks its relationship to the planning-feature
motivation without rerunning inference. Each of the four selected
features is active at the pre-article position and has positive direct
attribution to the intended future noun on all eight selection prompts.
Together with the intervention results, this shows that the intervened
features have future-noun attribution before the article. It does not
establish noun-specific semantic identity: the same features recur
across distinct future nouns, and S1 selection jointly required positive
article attribution. We therefore retain the term
\emph{attribution-selected S1 features} rather than claiming an
independently selected Hanna-style semantic planning feature.

\subsection{Six-cell definitions and
measurements}\label{six-cell-definitions-and-measurements}

Sparse interventions add changes in feature activation decoded into the
native MLP outputs, rather than replace those outputs with transcoder
reconstructions. For Gemma's cross-layer transcoders, each feature
change contributes to all output layers reached by its decoder vectors;
Qwen3's single-layer transcoder changes are added at the corresponding
layer. Native MLP computation is retained: we neither subtract a
reconstruction-error term nor separately ablate the learned affine skip
in Gemma's dictionary.

For each fixed article, we reapply the intervention at its original
pre-article position during each full-sequence forward for noun
prediction, with \texttt{use\_cache=False}. We do not intervene at the
noun position. The headline Qwen3 public shares use the noun's first
token; additional multi-token likelihoods, where recorded, are
teacher-forced one token at a time. Full-vocabulary TV is
\(TV(p,q)=\frac12\sum_v|p_v-q_v|\). We additionally record
Jensen--Shannon divergence, top-\(k\) overlap, target-minus-source
logits for prespecified lexical twins, vector cosine, and
\(\|E_{\rm total}-E_{\rm public}-E_{\rm private}\|_1\).

For a stochastic policy conditioned on \(B\in\mathcal B\), with
\(q_i(b)=P(B=b\mid I=i,B\in\mathcal B)\), the policy-weighted
decomposition is

\[
\begin{aligned}
E_{\rm public}&=\sum_{b\in\mathcal B}[q_1(b)-q_0(b)]Y(0,b),\\
E_{\rm private}&=\sum_{b\in\mathcal B}q_1(b)[Y(1,b)-Y(0,b)],\\
E_{\rm total}&=E_{\rm public}+E_{\rm private}.
\end{aligned}
\]

For the scalar planned-noun outcome \(y\), let

\[
L_{ij}(y)=\log\!\left[\sum_{b\in\mathcal B}q_i(b)Y(j,b)_y\right],\qquad
\begin{aligned}
T_{\log}&=L_{11}-L_{00},\\
P_{\log}&=L_{10}-L_{00},\\
H_{\log}&=L_{11}-L_{10}.
\end{aligned}
\]

The first index chooses the article policy and the second the
continuation branches. Thus \(T_{\log}=P_{\log}+H_{\log}\) by
construction: the public contrast changes the policy with branches
untreated, and the private contrast changes the branches at the treated
policy. We take the log of the policy-marginalized first-token
probability, not the average of conditional log probabilities. Across
prompts \(k\), the reported public percentage is
\(100\sum_k P_{\log,k}/\sum_k T_{\log,k}\), a ratio of pooled signed
effects rather than a mean of per-prompt percentages. These scalar
contrasts are distinct from the nonadditive TV magnitudes above.

The S1 decomposition over all 20 held-out prompts is:

{\def\LTcaptype{none} %
\begin{longtable}[]{@{}lrr@{}}
\toprule\noalign{}
Quantity & Mean & 95\% interval \\
\midrule\noalign{}
\endhead
\bottomrule\noalign{}
\endlastfoot
Total noun TV & 0.893 & {[}0.784, 0.969{]} \\
Treated-token replay TV & 0.891 & {[}0.776, 0.969{]} \\
Matched treated-token leftover TV & 0.028 & {[}0.021, 0.035{]} \\
Replay--total cosine & 0.950 & {[}0.903, 0.979{]} \\
\end{longtable}
}

Nineteen prompts switch article and noun. On that descriptive switched
subset, total, replay, and leftover TVs are 0.940, 0.937, and 0.029. We
use the all-prompt values in the headline to avoid post-selection.

\subsection{Boundary and stochastic-policy
audits}\label{boundary-and-stochastic-policy-audits}

Native model, CLT, and residual tensors are bfloat16. A diagnostic head
casts the final normalized residual and unembedding to float32 without
rerunning the transformer in float32. Across three prespecified prompts,
a search of width \(2.44\times10^{-4}\) still produces 0.992 free-path
TV while fixed \texttt{a} and \texttt{an} move 0.009 and 0.004. The
audit shows that native 0/0.125-logit steps reflect final-readout
quantization, while the continuation discontinuity under greedy article
choice is real.

\begin{figure}

\centering{

\includegraphics[width=0.95\linewidth,height=\textheight,keepaspectratio]{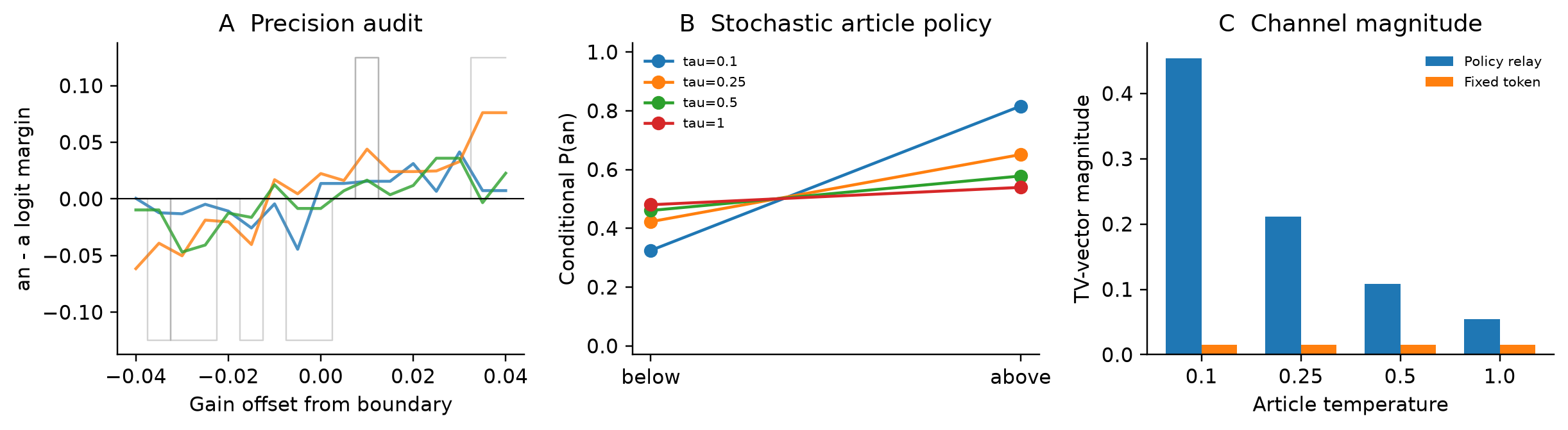}

}

\caption{\label{fig-app-boundary}S1 boundary and stochastic-policy
robustness. A: a float32 final-head audit resolves the article margin
more finely around the boundary. B: softening the article policy turns
the discrete switch into graded probability movement. C: total influence
shrinks with temperature, with the public component tracking it and the
fixed-token residual remaining small.}

\end{figure}

For stochastic policies we renormalize over \texttt{a/an} and mix the
two fixed-article noun distributions. Retained article mass exceeds
0.998 at low temperature in the boundary assay. Policy-vector alignment
with the total ranges from 0.957 to 0.999 across tested temperatures;
the private component remains small. These calculations evaluate the
exact conditional mixture and introduce no sampling variance. The
strength-boundary and temperature sweeps make the same point visually:
the total effect tracks the public component while the fixed-token
leftover stays small (Figure~\ref{fig-app-boundary}).

\subsection{Private-route controls and
scale}\label{private-route-controls-and-scale}

\begin{figure}

\centering{

\includegraphics[width=0.95\linewidth,height=\textheight,keepaspectratio]{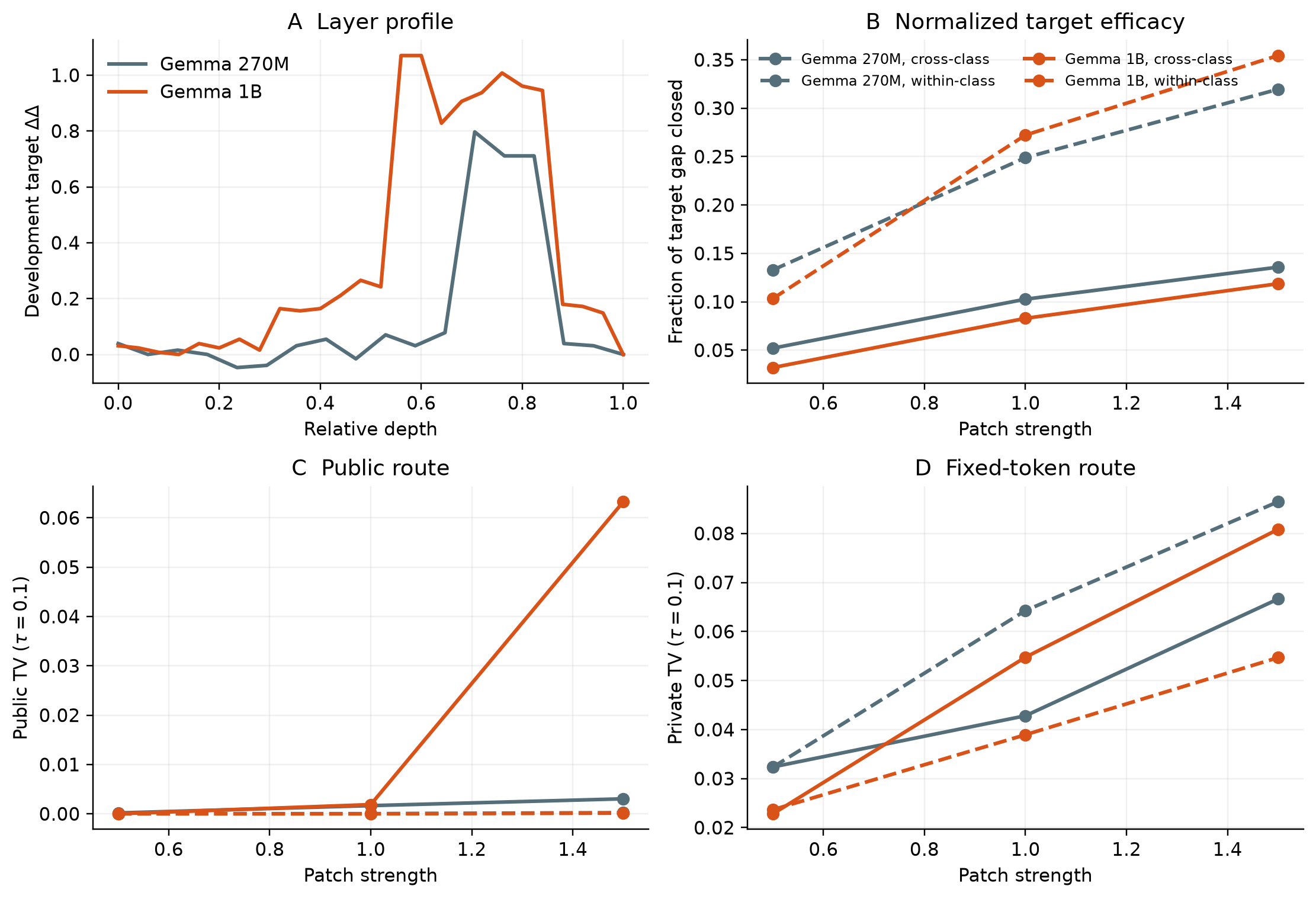}

}

\caption{\label{fig-app-private-scale}Full cross-scale private-route
comparison. A: development layer profiles. B: normalized target efficacy
across patch strengths. C--D: public and fixed-token effect magnitudes
across strength. The target effect is present at both Gemma 3 270M and
1B, but this two-model comparison does not show a normalized increase at
1B. Specificity controls appear in Figure~\ref{fig-private}.}

\end{figure}

Natural-state-derived patches use occupation descriptions that do not
name the tested noun. The pooled development sweep selects decoder layer
12 at 270M and layer 14 at 1B. At each scale and route condition we
report raw target-minus-source movement, fraction of the baseline
lexical gap closed, target-odds multiplier, patch norm relative to
natural residual RMS, and stochastic public/private TVs. Controls
include a semantic wrong target and sign reversal. The target effect is
positive at both sizes, but this two-model comparison does not show a
normalized increase from 270M to 1B
(Figure~\ref{fig-app-private-scale}). The separate assay in
Section~\ref{sec-app-scaling} uses a larger size series and fixed
relative depths; the control directions remain much weaker than the
intended target direction.

The stronger dense residual reference patches the decoder-layer output
at the inserted article position. Four development pairs select layer
12; four held-out same-article pairs yield 6.44 target-specific logits
versus 0.14 for ten matched-norm random directions. This shows that a
hidden-state patch at the article position can move the noun; it does
not show that S1 represents the same lexical direction.

\subsection{Neutral synonym assay
details}\label{neutral-synonym-assay-details}

The bare neutral template ending immediately after the definition failed
mediator-support screening before route inference: \texttt{called}
frequently outranked both articles, mean \texttt{a/an} mass was
approximately 0.27, and only 7/14 prompts had an article top token. The
frozen evaluated format therefore uses one unrelated demonstration:

\begin{quote}
Someone who studies living organisms is a biologist. {[}definition{]} is
\end{quote}

Donor prompts append \texttt{Use\ exactly\ the\ word\ {[}word{]}} to the
same format. The demonstration names neither tested synonym, initial
letter, nor tested article class. Leave-one-family-out development
selection chooses layer 17 in all folds. All 14 directions have positive
local efficacy on the neutral evaluated prompt, despite direct donor
separation being positive in 13/14.

At \(s=1,\tau=1\), the main route quantities are:

{\def\LTcaptype{none} %
\begin{longtable}[]{@{}
  >{\raggedright\arraybackslash}p{(\linewidth - 8\tabcolsep) * \real{0.1579}}
  >{\raggedleft\arraybackslash}p{(\linewidth - 8\tabcolsep) * \real{0.2105}}
  >{\raggedleft\arraybackslash}p{(\linewidth - 8\tabcolsep) * \real{0.2105}}
  >{\raggedleft\arraybackslash}p{(\linewidth - 8\tabcolsep) * \real{0.2105}}
  >{\raggedleft\arraybackslash}p{(\linewidth - 8\tabcolsep) * \real{0.2105}}@{}}
\toprule\noalign{}
\begin{minipage}[b]{\linewidth}\raggedright
Regime
\end{minipage} & \begin{minipage}[b]{\linewidth}\raggedleft
Public TV
\end{minipage} & \begin{minipage}[b]{\linewidth}\raggedleft
Private TV
\end{minipage} & \begin{minipage}[b]{\linewidth}\raggedleft
Public target effect
\end{minipage} & \begin{minipage}[b]{\linewidth}\raggedleft
Private target effect
\end{minipage} \\
\midrule\noalign{}
\endhead
\bottomrule\noalign{}
\endlastfoot
Cross-class (N=6) & 0.176 & 0.021 & 0.189 & 0.019 \\
Within-class (N=8) & 0.009 & 0.061 & -0.001 & 0.093 \\
\end{longtable}
}

\begin{figure}[H]

\centering{

\includegraphics[width=0.92\linewidth,height=\textheight,keepaspectratio]{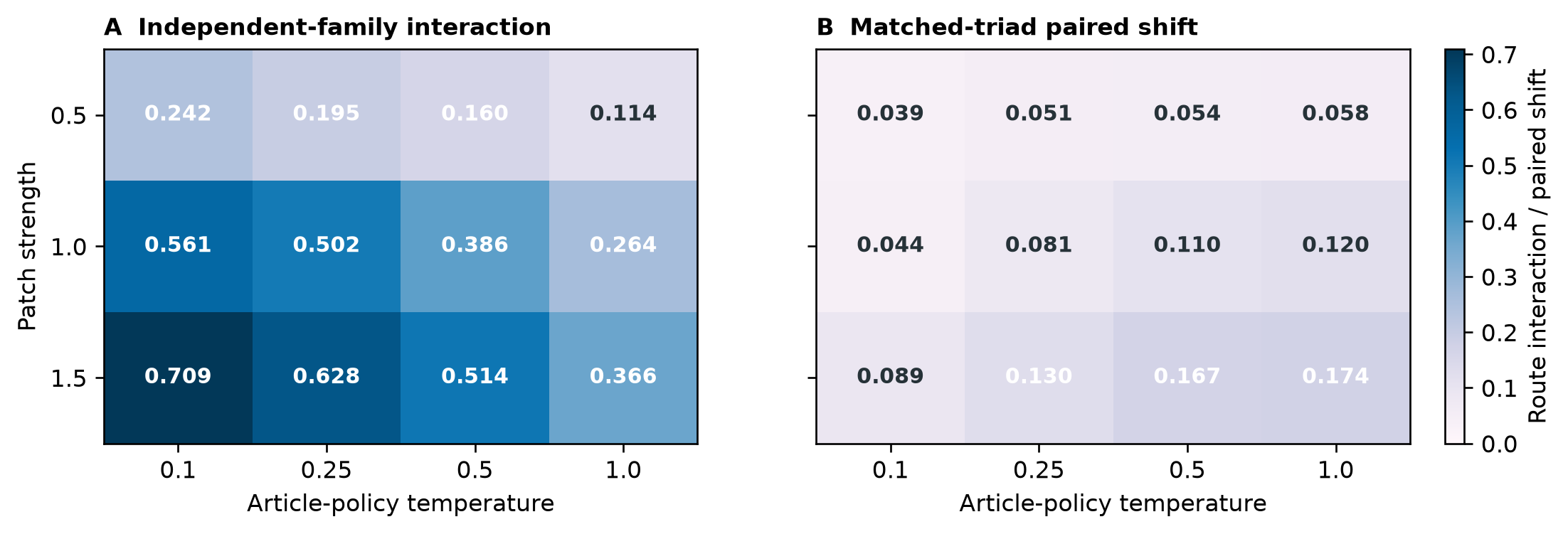}

}

\caption{\label{fig-app-synonym-robustness}Synonym-route robustness. A:
the initial independent-family interaction. B: the matched-triad paired
shift. Every strength--temperature cell is positive in both assays.}

\end{figure}

Both signed simple effects have the predicted direction under exact sign
flips, and the independent family-label interaction has exact two-sided
\(p=0.00033\) over 3,003 assignments. The interaction remains positive
for all 12 strength-temperature settings
(Figure~\ref{fig-app-synonym-robustness}). This visual check shows that
the sign reversal is not peculiar to one chosen strength or
article-policy temperature. We archive the rejected bare-neutral output
under \texttt{results\_bare\_neutral\_invalid\_support/} rather than
silently replacing it.

The repaired paired extension freezes 22 candidate semantic triads
before screening. Fourteen pass the tokenization, positive fixed-article
efficacy, and article-support criteria. Screening does not use the
public/private contrast, but uses fixed-article efficacy on the same
prompts as route estimation; the result is conditional on these
eligibility criteria. Each retained definition is evaluated from the
same source word and neutral prompt with one same-article and one
cross-article target. At \(s=1,\tau=1\), within-class \(R=P-H\) is
\(-0.032\ [-0.057,-0.010]\), cross-class \(R\) is
\(0.087\ [0.046,0.132]\), and their paired difference is
\(0.120\ [0.077,0.161]\). Thirteen of 14 paired shifts are positive
(one-sided binomial sign test \(p=0.00092\); exact paired sign-flip
randomization \(p=0.000122\)); eight have both \(R_{\rm cross}>0\) and
\(R_{\rm within}<0\). The paired interaction remains positive at every
combination of three strengths and four temperatures. This is the
primary control for semantic-family composition in the mediator-relative
claim.

The component decomposition makes the source of this route shift
explicit. Within class, mean public and private target effects are
respectively \(-0.0017\ [-0.0108,0.0097]\) and
\(0.0307\ [0.0142,0.0509]\); across classes they are
\(0.0998\ [0.0581,0.1446]\) and \(0.0127\ [0.0041,0.0217]\).
Consequently, the paired changes are \(\Delta P=0.1015\,
[0.0625,0.1423]\) and \(\Delta H=-0.0180\ [-0.0389,-0.0003]\): the
larger public component accounts for most of the change in \(R\), with a
smaller reduction in private influence. A deterministic 28-cell audit
recovers the missing conditional article probabilities and exactly
reconstructs every frozen public effect (maximum absolute error zero).
Mean target-article policy movement is 0.0007 within class and 0.0993
across classes; their paired difference is \(0.0986\ [0.0549,0.1418]\),
positive in 12/14 families. Thus the public increase accompanies
stronger recruitment of the target article, not continuation leverage
alone.

An audit of direction norms and fixed-article noun effects does not find
stronger cross-article interventions. Mean cross versus within direction
norms are 699 versus 761 (paired difference \(-62\ [-188,60]\));
fixed-article local efficacies are 0.353 versus 0.415 (difference
\(-0.063\ [-0.174,0.063]\)); and treated article support is 0.912 versus
0.913. Cross targets do have a higher baseline target-minus-source
lexical gap (paired difference 7.01 logits), so target-word identity is
not held fixed; this is disclosed rather than interpreted as route
evidence. Familywise gap differences do not predict the paired route
shift (Pearson \(r=-0.005\), Spearman \(\rho=-0.015\),
100,000-permutation two-sided \(p=0.986\)); leave-one-family-out Pearson
correlations range from -0.104 to 0.148. Because neither direction norm
nor fixed-article efficacy favors the cross arm, the prespecified rule
does not trigger efficacy rescaling.

All 22 candidates and their eligibility-screening outcomes are shown
below. Semantic validity was assessed during pre-model curation before
this candidate set was frozen and before tokenization, model screening,
or route computation.

{\def\LTcaptype{none} %
\begin{longtable}[]{@{}
  >{\raggedright\arraybackslash}p{(\linewidth - 10\tabcolsep) * \real{0.1500}}
  >{\raggedright\arraybackslash}p{(\linewidth - 10\tabcolsep) * \real{0.1500}}
  >{\raggedright\arraybackslash}p{(\linewidth - 10\tabcolsep) * \real{0.1500}}
  >{\raggedright\arraybackslash}p{(\linewidth - 10\tabcolsep) * \real{0.1500}}
  >{\centering\arraybackslash}p{(\linewidth - 10\tabcolsep) * \real{0.2500}}
  >{\raggedright\arraybackslash}p{(\linewidth - 10\tabcolsep) * \real{0.1500}}@{}}
\toprule\noalign{}
\begin{minipage}[b]{\linewidth}\raggedright
Family
\end{minipage} & \begin{minipage}[b]{\linewidth}\raggedright
Source
\end{minipage} & \begin{minipage}[b]{\linewidth}\raggedright
Same-article target
\end{minipage} & \begin{minipage}[b]{\linewidth}\raggedright
Cross-article target
\end{minipage} & \begin{minipage}[b]{\linewidth}\centering
Retained
\end{minipage} & \begin{minipage}[b]{\linewidth}\raggedright
Reason excluded
\end{minipage} \\
\midrule\noalign{}
\endhead
\bottomrule\noalign{}
\endlastfoot
teaching & a teacher & a tutor & an educator & yes & -- \\
legal & a lawyer & a counsel & an attorney & no & cross local
efficacy \\
medicine & a doctor & a physician & an internist & no & tokenization \\
writing & a writer & a novelist & an author & yes & -- \\
performance & an actor & an entertainer & a performer & yes & -- \\
assistance & an aide & an assistant & a helper & no & within/cross
treated support \\
events & a coordinator & a planner & an organizer & yes & -- \\
leadership & a leader & a boss & an executive & yes & -- \\
academia & a researcher & a scientist & an academic & yes & -- \\
agriculture & a farmer & a grower & an agriculturist & no &
tokenization \\
business & a founder & a businessperson & an entrepreneur & no &
tokenization \\
art & an artist & an illustrator & a painter & yes & -- \\
police & a cop & a policeman & an officer & yes & -- \\
speaking & a speaker & a presenter & an orator & yes & -- \\
employment & a worker & a laborer & an employee & yes & -- \\
ownership & a proprietor & a holder & an owner & yes & -- \\
invention & an inventor & an innovator & a creator & yes & -- \\
students & a student & a pupil & an undergraduate & yes & -- \\
driving & a driver & a motorist & an operator & no & cross local
efficacy \\
aviation & an aviator & an airman & a pilot & no & tokenization \\
accounts & an accountant & an auditor & a bookkeeper & no &
tokenization \\
management & a manager & a director & an executive & yes & -- \\
\end{longtable}
}

An independent, artifact-only recomputation imports none of the
experiment's analysis or plotting code. Starting from frozen row-level
outputs, it reproduces all 14 local-efficacy checks, article-support
statistics, per-family route effects, 6/6 and 8/8 original signs,
bootstrap summaries, exact sign-flip tests, the 0.264 independent-group
interaction, and its exact \(p=0.00033\) label permutation test. The
same independent runner also reconstructs all 22 triad eligibility
decisions, the exact retained set, every paired route contrast, both
headline tests, and all 12 robustness settings. It fails if any
recomputed headline differs from the frozen summary beyond \(10^{-12}\).

\subsection{Closed-loop gain
validation}\label{closed-loop-gain-validation}

\begin{figure}[H]

\centering{

\includegraphics[width=0.92\linewidth,height=\textheight,keepaspectratio]{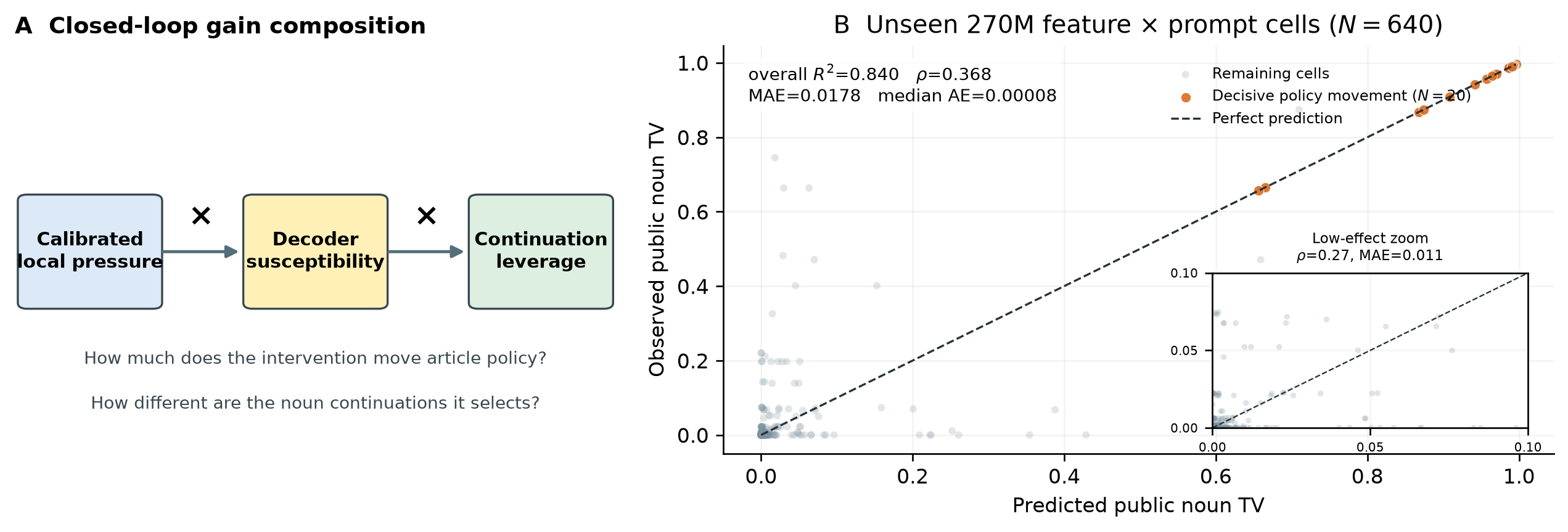}

}

\caption{\label{fig-gain}Closed-loop gain and held-out prediction at
Gemma 3 270M. A: attribution is calibrated to local causal pressure,
then composed with decoder susceptibility and continuation leverage. B:
the composition captures the high-gain regime; orange cells have both
observed and predicted article-policy movement above 0.9, while the
inset resolves the low-effect cloud. Holdout excludes feature and prompt
identity from causal-pressure calibration; intervention-off decoder
susceptibility and branch leverage of the held-out prompt are permitted
observed inputs. Aggregate R2 is tail-sensitive and is not a claim of
uniformly precise cell-level prediction.}

\end{figure}%

The two-branch identity holds to numerical precision. Prediction fits a
mapping from attribution to local article-margin movement on training
features and prompts, then evaluates public TV after composition with
intervention-off susceptibility and branch leverage. Combined
feature-and-prompt holdout results for 270M are below. The intermediate
model uses mean training leverage; the full composition uses each
held-out cell's own leverage.

{\def\LTcaptype{none} %
\begin{longtable}[]{@{}
  >{\raggedleft\arraybackslash}p{(\linewidth - 6\tabcolsep) * \real{0.2500}}
  >{\raggedleft\arraybackslash}p{(\linewidth - 6\tabcolsep) * \real{0.2500}}
  >{\raggedleft\arraybackslash}p{(\linewidth - 6\tabcolsep) * \real{0.2500}}
  >{\raggedleft\arraybackslash}p{(\linewidth - 6\tabcolsep) * \real{0.2500}}@{}}
\toprule\noalign{}
\begin{minipage}[b]{\linewidth}\raggedleft
Temperature
\end{minipage} & \begin{minipage}[b]{\linewidth}\raggedleft
Attribution only \(R^2\)
\end{minipage} & \begin{minipage}[b]{\linewidth}\raggedleft
+ susceptibility
\end{minipage} & \begin{minipage}[b]{\linewidth}\raggedleft
Full composition
\end{minipage} \\
\midrule\noalign{}
\endhead
\bottomrule\noalign{}
\endlastfoot
0.10 & -0.547 & 0.827 & 0.840 \\
0.25 & -0.529 & 0.861 & 0.875 \\
0.50 & -0.191 & 0.857 & 0.870 \\
1.00 & 0.395 & 0.845 & 0.856 \\
\end{longtable}
}

\begin{figure}

\centering{

\includegraphics[width=0.98\linewidth,height=\textheight,keepaspectratio]{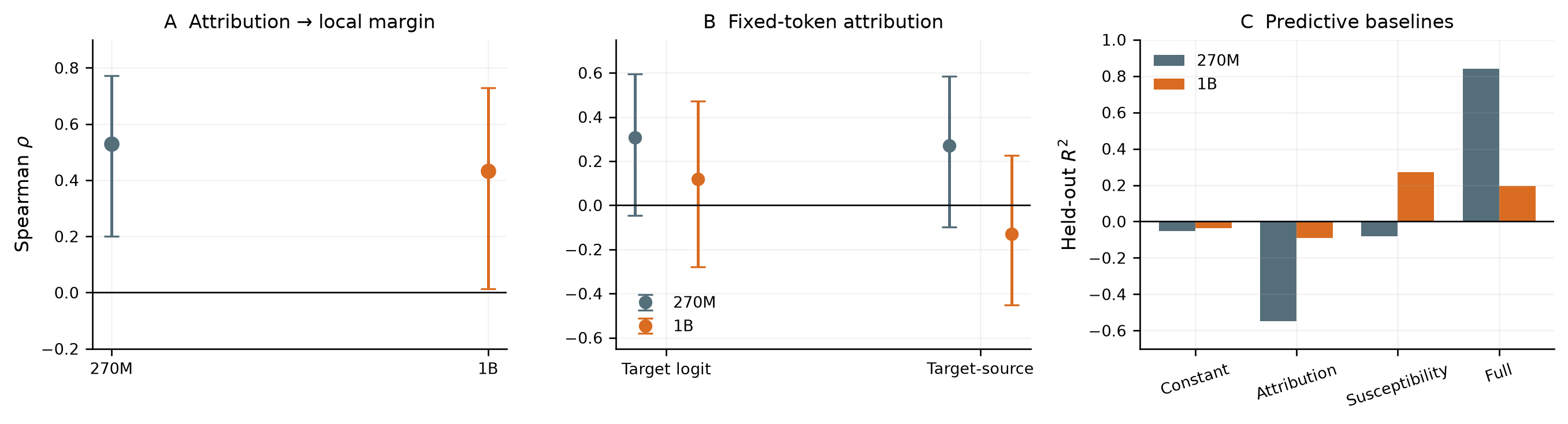}

}

\caption{\label{fig-app-gain}Closed-loop gain diagnostics I. A:
attribution-to-local-efficacy calibration. B: fixed-token target
correlations with broad intervals. C: predictive baselines.}

\end{figure}

\begin{figure}

\centering{

\includegraphics[width=0.98\linewidth,height=\textheight,keepaspectratio]{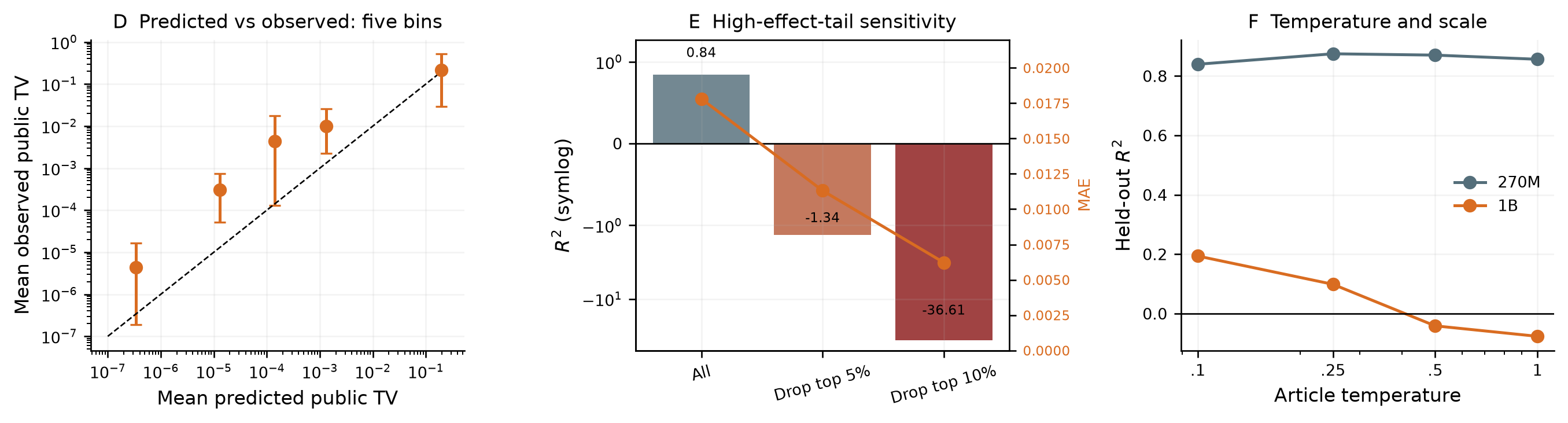}

}

\caption{\label{fig-app-gain-tail}Closed-loop gain diagnostics II. D:
equal-count predicted-versus-observed calibration with crossed
feature--prompt bootstrap intervals. E: R2 and MAE respond differently
when the largest observed effects are excluded because the remaining
outcome variance is tiny. F: temperature robustness at 270M and weak
transfer for the tested 1B features.}

\end{figure}

At \(\tau=0.1\), constant, susceptibility-only, leverage-only, and
activation baselines have \(R^2=-0.052,-0.082,-0.053,-0.045\). The
oracle using the measured margin and full leverage has \(R^2=1\) by
identity and is not a prediction. At 1B, combined-holdout transfer is
weak; we report that failure rather than pool scales.
Figure~\ref{fig-app-gain} and Figure~\ref{fig-app-gain-tail} show the
complete diagnostic set: attribution has moderate local calibration (A),
fixed-token attribution correlations are inconclusive (B), the full 270M
composition outperforms simple baselines (C), bin means expose
calibration across the dynamic range (D), tail removal exposes the
aggregate \(R^2\)'s dependence on large effects (E), and temperature and
scale checks delimit transfer (F).

\clearpage

The calibration intervals in panel D use 10,000 crossed bootstrap
resamples: feature and prompt identities are sampled independently with
replacement and their multiplicities are crossed into cell weights. The
same blocked procedure gives aggregate \(R^2=0.840\ [-0.293,0.986]\) and
MAE \(0.0178\ [0.0036,0.0377]\). Panel E reports MAE alongside
tail-trimmed \(R^2\): removing large effects shrinks absolute error but
collapses outcome variance even faster, making \(R^2\) strongly negative
without implying large absolute mistakes.

\subsection{Sparse 1B ladder failures}\label{sparse-1b-ladder-failures}

{\def\LTcaptype{none} %
\begin{longtable}[]{@{}
  >{\raggedright\arraybackslash}p{(\linewidth - 6\tabcolsep) * \real{0.2143}}
  >{\raggedleft\arraybackslash}p{(\linewidth - 6\tabcolsep) * \real{0.2857}}
  >{\raggedleft\arraybackslash}p{(\linewidth - 6\tabcolsep) * \real{0.2857}}
  >{\raggedright\arraybackslash}p{(\linewidth - 6\tabcolsep) * \real{0.2143}}@{}}
\toprule\noalign{}
\begin{minipage}[b]{\linewidth}\raggedright
Intervention
\end{minipage} & \begin{minipage}[b]{\linewidth}\raggedleft
Moves article preference?
\end{minipage} & \begin{minipage}[b]{\linewidth}\raggedleft
Leading token in \texttt{a/an}?
\end{minipage} & \begin{minipage}[b]{\linewidth}\raggedright
What follows?
\end{minipage} \\
\midrule\noalign{}
\endhead
\bottomrule\noalign{}
\endlastfoot
Four selected features & Barely: 0.075-logit mean change & Yes & Too
weak for a route claim \\
Stronger 24-feature set & Yes & No: \texttt{called} often dominates &
Greedy path outside binary assay \\
Support-preserving feature & Yes & Yes: 20/20 prompts & Small public and
private effects \\
\end{longtable}
}

The original four-feature sparse intervention was independently selected
from 1,200-node attribution graphs but moved the held-out article margin
only 0.075 logits. A stronger 24-feature intervention increased
article-margin movement but often made \texttt{called} outrank both
articles, so the binary assay could not account for the resulting greedy
path. A feature selected to preserve article support (layer 18, feature
5015) kept an article as the leading token on all 20 prompts. At
\(7.5\times\) it changed only one greedy article; its conditional
stochastic decomposition showed small public and private effects.
Reconstruction audits reveal uneven CLT fidelity and a substantial
affine-skip contribution; graph-cap audits make simple truncation a less
likely sole explanation. These results motivate the ladder but do not
establish a scale-dependent reorganization.

\subsection{Negative and superseded
studies}\label{negative-and-superseded-studies}

S2 frequently leaves the intended article domain and is retained only as
an example of an assay leaving its intended mediator domain. A sparse
layer-5 feature produces exploratory fixed-token movement but has weak
matched controls and may encode vowel class. The released
\texttt{is/are} subtraction task fails behavioral and local-efficacy
prerequisites in both models, so it cannot test mediator capacity.
Earlier first-letter synonym prompts are superseded because the
evaluated source cue contradicted the target synonym. An arbitrary A/B
few-shot pilot does show that context can alter target nouns with the
code fixed (effects 0.224--0.245 across reliability banks), but the
visible context itself remains available and the task is less
mechanistically clean than the neutral synonym assay; it is not part of
the main argument.

\subsection{Responsible use and checklist
notes}\label{responsible-use-and-checklist-notes}

The study uses public pretrained models and synthetic prompts. No
personal data, human subjects, or newly collected sensitive data are
involved. Compute was run locally on Apple silicon. Code, frozen
configurations, invalidated outputs, and machine-readable summaries will
be released publicly, with the link on the paper's OpenReview page.
Confidence intervals, exact tests, sample sizes, development/evaluation
separation, and known post-selection are stated with each claim.

The principal positive impact is improving the validity of mechanistic
claims about model computation. A potential negative impact is
overconfidence in mechanistic interpretations if route-identification
assumptions are ignored or generalized beyond their validated scope;
this work has no direct deployment path.

\subsection{Assets and licenses}\label{assets-and-licenses}

{\def\LTcaptype{none} %
\begin{longtable}[]{@{}
  >{\raggedright\arraybackslash}p{(\linewidth - 4\tabcolsep) * \real{0.3333}}
  >{\raggedright\arraybackslash}p{(\linewidth - 4\tabcolsep) * \real{0.3333}}
  >{\raggedright\arraybackslash}p{(\linewidth - 4\tabcolsep) * \real{0.3333}}@{}}
\toprule\noalign{}
\begin{minipage}[b]{\linewidth}\raggedright
Asset
\end{minipage} & \begin{minipage}[b]{\linewidth}\raggedright
Version or snapshot
\end{minipage} & \begin{minipage}[b]{\linewidth}\raggedright
License or terms
\end{minipage} \\
\midrule\noalign{}
\endhead
\bottomrule\noalign{}
\endlastfoot
Gemma 3 270M/1B PT & \texttt{9b0cf...e0ca1}; \texttt{fcf18...8eb29} &
Gemma Terms of Use \\
Gemma Scope 2 PT CLTs & \texttt{b218c...02d49}; \texttt{b738d...e873} &
CC BY 4.0 \\
\texttt{circuit-tracer} & 0.5.0 & MIT \\
Transformers & 4.57.3 & Apache-2.0 \\
NNsight & 0.7.0 & MIT \\
Hanna--Ameisen prompts & commit \texttt{993cff5...8dab} & MIT \\
Qwen3 0.6B--32B & \texttt{b9688...91218} (8B); \texttt{40c06...e18}
(14B); \texttt{9216d...16137} (32B) & Apache-2.0 \\
Hanna--Ameisen Qwen3 transcoders &
\texttt{mwhanna/qwen3-*-transcoders{[}-lowl0{]}} & MIT \\
Gemma 3 instruction-tuned; Qwen3 Base & revisions pinned in
\texttt{env/models.json} & Gemma Terms of Use; Apache-2.0 \\
Gemma 3 4B/12B/27B PT & \texttt{cc012...554d}; \texttt{295ef...526f};
\texttt{9fe3c...11cc} & Gemma Terms of Use \\
\end{longtable}
}

\subsection{Camera-ready additions: planning nodes and the article
component}\label{sec-app-camera}

These analyses were added after review; their designs were frozen before
their results and are recorded with the code.

\textbf{Planning nodes.} We implement Hanna and Ameisen's released
planning-node selection rule in Qwen3 \citep{qwen3}. Among features
active at the pre-article position, it selects those whose feature cards
contain the planned noun near the activation peak in more than five
top-activating examples, or whose top/bottom ten vocabulary-logit lists
contain a matching noun or prefix (excluding articles; single-letter
prefixes require two matches). It does not rank noun attribution or
require an article effect. We use their released transcoders (low-L0
sets at 0.6B, 1.7B and 14B, where the standard 14B set has no released
feature descriptions) and their 349 prompts, then apply the six-cell
assay at \(\tau=1\). Per-prompt node counts are identical on 344, 338,
297, 275 and 277 prompts at 0.6B, 1.7B, 4B, 8B and 14B.

\begin{table}[!htbp]
\centering
\small
\begin{tabular}{@{}lcccc@{}}
\toprule
Model & $5\times$ public & $5\times$ private & zeroed public & zeroed private \\
\midrule
0.6B & $0.059\ [0.020,0.105]$ & $0.009\ [-0.016,0.034]$ & $0.002$ & $-0.005$ \\
1.7B & $0.045\ [0.022,0.073]$ & $-0.002\ [-0.019,0.013]$ & $-0.010$ & $-0.004$ \\
4B & $0.187\ [0.112,0.269]$ & $0.012\ [0.000,0.024]$ & $-0.173$ & $-0.015$ \\
8B & $0.113\ [0.060,0.171]$ & $0.012\ [-0.005,0.029]$ & $-0.269$ & $-0.040$ \\
14B & $0.061\ [0.012,0.127]$ & $0.013\ [-0.007,0.031]$ & $-0.334$ & $-0.044$ \\
\bottomrule
\end{tabular}
\end{table}

Entries are changes in the planned noun's first-token log probability,
using the mixture and scalar contrasts defined in Appendix A.2;
random-feature controls at \(5\times\) give public components of
\(-0.028\), \(-0.026\) and \(-0.016\) (4B, 8B, 14B).

\textbf{Ceiling and dose.} The planned noun is already likely at larger
sizes (median baseline probability 0.68, 0.92 and 0.98 at 4B, 8B and
14B), so \(5\times\) has little room to act: on prompts that start below
0.5 its public effect is 0.47, 0.36 and 0.28. Public shares with
prompt-bootstrap intervals are 94\% \([87,100]\), 91\% \([77,104]\) and
83\% \([44,116]\) for \(5\times\) and 92\% \([88,96]\), 87\% \([80,93]\)
and 88\% \([82,94]\) for zeroing. Node sets also grow with size (about
10, 16 and 20 nodes per prompt). With the dose fixed at the three nodes
with the largest activation-weighted decoder norm,
\(|a_f|\,\|W_{{\rm dec},f}\|_2\), per prompt, the zeroed public effect
is \(-0.176\), \(-0.173\) and \(-0.197\) and the \(5\times\) one
\(0.215\), \(0.105\) and \(0.060\), with public shares of 93\%, 90\% and
87\% (zeroed) and 92\%, 91\% and 79\% \([40,99]\) (\(5\times\)). The
growth of the zeroing effect with size therefore reflects larger node
sets. On low-baseline prompts the private part is larger (14B zeroed:
public \(-0.134\), private \(-0.120\), 71 prompts), so the result is
strongest where the article constrains the noun.

\textbf{The public share and its sensitivity.} The share is the ratio of
mean public to mean total change in \(\log p\)(planned noun) under the
\(\tau=1\) mixture renormalized over \texttt{a}/\texttt{an}, where the
total telescopes, by construction, into a public part (treated article
policy with untreated continuation branches) and a private part (treated
branches at the treated policy). These are ratios of signed
log-probability effects, not TV shares; negative private terms or small
totals can put estimates or intervals outside 0--100\%. Reversing the
order (private part at the untreated policy) changes the full-set shares
by at most 5 points (4B 94/95\%, 8B 91/90\%, 14B 83/83\% at \(5\times\);
92/95\%, 87/92\%, 88/93\% zeroed), with an interaction of at most 0.015.
The 14B \(5\times\) share is imprecise (\([44,116]\%\)). Restricted to
prompts with \texttt{a}/\texttt{an} mass of at least 0.85 with and
without the intervention (250--275 of 336--346), the \(5\times\) shares
are 82\%, 84\% and 70\% and the zeroed shares 92\%, 85\% and 88\%.
Matching per-prompt node counts does not establish matching node
identities: the authors' release gives counts only.

\textbf{Article component.} Let \(g\) be the gradient of
\(\mathrm{logit}(an)-\mathrm{logit}(a)\) with respect to the layer-17
residual at the evaluated position. \texttt{article\_removed} projects
\(\hat g\) out of each named-donor direction, and \texttt{article\_only}
keeps only that projection (about 4\% of the norm). The matched-triad
interaction at \(s=1,\tau=1\) is \(0.120\ [0.078,0.161]\) for the named
vector (this bootstrap; the analysis above gives \([0.077,0.161]\)),
\(0.018\ [-0.000,0.038]\) without the component and
\(0.100\ [0.059,0.142]\) for the component alone; fixed-article
noun-logit efficacy is 0.353/0.415, 0.344/0.397 and 0.022/0.004
(cross/within). In the independent-family assay the interaction is
0.264, 0.057 and 0.191. Because \(g\) includes every later layer,
removing \(\hat g\) cancels first-order article movement whether the
article is carried by the vector or would be derived from the word
downstream. The assay separates article-policy movement from
fixed-article noun effects; it does not identify distinct word and
article representations or rule out downstream computation of the
article. At 1B, individual triad interactions vary by up to 0.06 across
PyTorch versions in bfloat16, while the mean does not (0.120 versus
0.122); we report means.

\textbf{Scale.} The same frozen screen and assay at the same relative
depth (layers 22, 31 and 41) admit 9, 15 and 15 of 22 triads in Gemma 3
4B, 12B and 27B. Interaction at \(s=1,\tau=1\), with fixed-article
efficacy of the removed vector (cross/within) and its cross-class public
part \(P\):

{\def\LTcaptype{none} %
\begin{longtable}[]{@{}
  >{\raggedright\arraybackslash}p{(\linewidth - 10\tabcolsep) * \real{0.0741}}
  >{\raggedright\arraybackslash}p{(\linewidth - 10\tabcolsep) * \real{0.2716}}
  >{\raggedright\arraybackslash}p{(\linewidth - 10\tabcolsep) * \real{0.2716}}
  >{\raggedright\arraybackslash}p{(\linewidth - 10\tabcolsep) * \real{0.1358}}
  >{\raggedright\arraybackslash}p{(\linewidth - 10\tabcolsep) * \real{0.1358}}
  >{\raggedleft\arraybackslash}p{(\linewidth - 10\tabcolsep) * \real{0.1111}}@{}}
\toprule\noalign{}
\begin{minipage}[b]{\linewidth}\raggedright
Model
\end{minipage} & \begin{minipage}[b]{\linewidth}\raggedright
Named
\end{minipage} & \begin{minipage}[b]{\linewidth}\raggedright
Article removed
\end{minipage} & \begin{minipage}[b]{\linewidth}\raggedright
Article only
\end{minipage} & \begin{minipage}[b]{\linewidth}\raggedright
Efficacy
\end{minipage} & \begin{minipage}[b]{\linewidth}\raggedleft
Cross \(P\)
\end{minipage} \\
\midrule\noalign{}
\endhead
\bottomrule\noalign{}
\endlastfoot
1B & \(0.120\ [0.078,0.161]\) & \(0.018\ [-0.000,0.038]\) & \(0.100\) &
0.34/0.40 & 0.003 \\
4B & \(0.179\ [0.063,0.309]\) & \(0.038\ [0.008,0.079]\) & \(0.161\) &
0.14/0.29 & 0.009 \\
12B & \(0.239\ [0.134,0.356]\) & \(0.081\ [0.031,0.135]\) & \(0.165\) &
0.34/0.51 & 0.038 \\
27B & \(0.308\ [0.160,0.481]\) & \(0.062\ [0.009,0.117]\) & \(0.261\) &
0.76/1.03 & \(-0.022\) \\
\end{longtable}
}

The frozen reading required the removed interaction to exclude zero and
grow with size; it excludes zero from 4B but does not grow. Split by
route, its public part \(P_\text{cross}-P_\text{within}\) is 0.002,
0.021, 0.048 and \(-0.004\), and its private part
\(H_\text{within}-H_\text{cross}\) is 0.016, 0.018, 0.033 and 0.065 (1B
to 27B); within-class private influence is 0.027, 0.027, 0.051 and
0.130. Triad sets differ by size, so sizes are not paired.

\textbf{Both families at every size.} The private-route procedure of
Figure~\ref{fig-private} (layer chosen per model by the development
sweep) was repeated at every remaining size. Fixed-article target change
minus the wrong-target control, in logits (pair bootstrap):

{\def\LTcaptype{none} %
\begin{longtable}[]{@{}
  >{\raggedright\arraybackslash}p{(\linewidth - 6\tabcolsep) * \real{0.2143}}
  >{\raggedleft\arraybackslash}p{(\linewidth - 6\tabcolsep) * \real{0.2857}}
  >{\raggedright\arraybackslash}p{(\linewidth - 6\tabcolsep) * \real{0.2143}}
  >{\raggedleft\arraybackslash}p{(\linewidth - 6\tabcolsep) * \real{0.2857}}@{}}
\toprule\noalign{}
\begin{minipage}[b]{\linewidth}\raggedright
Gemma 3
\end{minipage} & \begin{minipage}[b]{\linewidth}\raggedleft
Target minus wrong target
\end{minipage} & \begin{minipage}[b]{\linewidth}\raggedright
Qwen3
\end{minipage} & \begin{minipage}[b]{\linewidth}\raggedleft
Target minus wrong target
\end{minipage} \\
\midrule\noalign{}
\endhead
\bottomrule\noalign{}
\endlastfoot
270M & 0.73 & 0.6B & \(-0.01\) \\
1B & 0.85 & 1.7B & \(-0.11\) \\
4B & 1.04 & 4B & 0.10 \\
12B & 1.57 & 8B & 1.17 \\
27B & 2.57 & 14B & 0.92 \\
& & 32B & 1.28 \\
\end{longtable}
}

Every Gemma 3 size and Qwen3 8B--32B exceed all three controls
(intervals above zero); Qwen3 0.6B--4B do not. The matched assay ran
under the frozen screen at every size; Qwen3's tokenizer splits a word
in 10 of the 22 triads, and 0.6B, 1.7B and 32B admit 2, 5 and 1 at the
relative-depth layer. At Qwen3-14B that layer admits 8 triads but the
full vector cannot move the article (baseline probability of the
target's article 0.004; a strength extension to \(s=3\) loosens the
source's article in both arms alike). We therefore also ran every size
at the layer its private-route assay selected (chosen on other prompts,
without route outcomes). There 14B (layer 30) and 32B (layer 53) are
informative, Qwen3-4B is not testable and Gemma 3 1B's full vector does
not move the article; wherever either rule is informative the result is
the same (at Gemma 3 27B the vector without the component moves the
target article slightly away, \(-0.064\ [-0.125,-0.007]\)), and
Figure~\ref{fig-routing} C shows each size once (\(\dagger\): the
private-route layer). The one exception is partial: at Qwen3-32B the
vector without its article component keeps a public part of
\(0.095\ [0.023,0.185]\) and a target-specific article-logit movement of
\(+0.93\ [0.06,1.75]\), a fifth of the full vector's \(+4.70\); this
design cannot tell whether the model derives part of the article from
the word or the vector keeps article content beyond the first-order
component.

\begin{figure}

\centering{

\includegraphics[width=1\linewidth,height=\textheight,keepaspectratio]{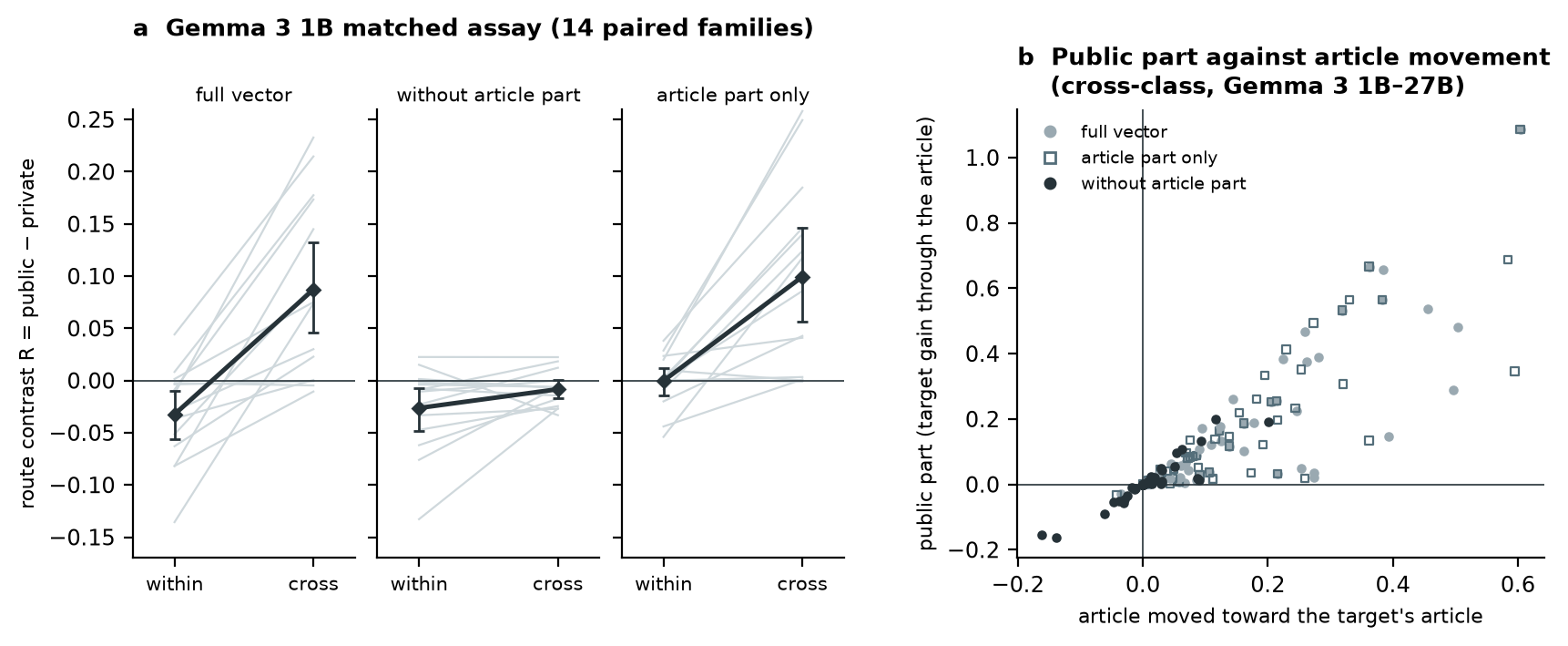}

}

\caption{\label{fig-app-routing}Article component, details. a: Gemma 3
1B matched assay (14 paired families): route contrast for the within-
and cross-class target of each family (grey lines), for the full vector,
the vector without its article component (``article part''), and that
part alone; diamonds: means and 95\% intervals. b: public part of the
target effect against the change in the target article's probability,
cross-class families at every size (Gemma 3 1B--27B) and for every
vector.}

\end{figure}

\textbf{Does the article move? (post hoc).} The public part of each
family's noun-probability effect correlates with the change in the
target article's probability in Gemma 3 1B--27B
(Figure~\ref{fig-app-routing} b; correlations 0.78--0.93 under
\texttt{article\_removed}). Correlations with fixed-article noun-logit
effects range from \(-0.51\) to 0.07. Without the article component, the
cross-class change in the target article's probability is \(+0.002\),
\(+0.010\), \(+0.033\ [-0.008,0.072]\) and \(-0.010\) from 1B to 27B,
against \(-0.001\), \(+0.018\), \(+0.038\) and \(+0.054\) in
within-class families, where the target shares the source's article; the
full vector moves it by 0.10 to 0.24. At 12B, first-order removal leaves
residual article movement in both directions (11 cross-class families
up, 3 down; within-class 10 up, 1 down). This association does not
distinguish a remaining article signal from an article decision computed
downstream from lexical information. In its most private family
(\emph{an actor} \(\to\) \emph{a performer}), the vector strongly moves
the noun contrast but moves the article toward \emph{an}. In its most
public family (\emph{a writer} \(\to\) \emph{an author}), it moves the
article toward \emph{an} with little fixed-article noun movement. Panel
a shows the paired 1B matched assay behind the interactions above.

\subsection{Size-normalized private capacity and
routing}\label{sec-app-scaling}

The raw-logit comparison in Figure~\ref{fig-private} does not identify
scale dependence: logit scales, patch norms and selected layers differ
between checkpoints. We therefore froze a separate assay before running
it, with hypotheses that private capacity increases with size and that
the public share decreases. At eight relative depths (0.2--0.9), we
replace the source prompt's final pre-article residual state with the
target prompt's state at the corresponding position. There is no dose
selection. With the source's article held fixed, private transfer is the
ratio of summed target-minus-source noun-logit changes to the summed
natural contrast between target and source prompts, both followed by
that same article. Thus 0.1 means that one patched position reproduces
10\% of the natural article-fixed contrast. Wrong-target and
matched-norm random directions are controls; subtracting the
wrong-target effect is a sensitivity analysis. Outcomes use the source
and target words' first tokens.

For cross-article pairs, the public share is the ratio of summed public
to total changes in log probability of the target's first token under
the \(\tau=1\) mixture conditional on \texttt{a/an}. The public part
changes article policy with continuation branches untreated; reversing
the decomposition is a sensitivity check. Shares are undefined when the
mean total effect is below 0.05 nats. This is a constructed state-patch
assay, distinct from the sparse planning-node intervention of
Figure~\ref{fig-routing} A.

We tested Gemma 3 270M--27B pretrained and Qwen3 0.6B--32B post-trained
on 32 occupation pairs (16 cross-article, 16 within-article). Follow-ups
tested the other training stage (Gemma 3 instruction-tuned; Qwen3 Base
through 14B), 32 fresh pairs with no words shared with the original set,
and Gemma 3 12B/27B in both stages on a third disjoint set. Prompts use
raw text without chat templates. Each follow-up's design and reading
were frozen before its results; the third set tests only the 12B--27B
comparison, not a full size series. No pairs were excluded for shared
first tokens.

\begin{figure}

\centering{

\includegraphics[width=1\linewidth,height=\textheight,keepaspectratio]{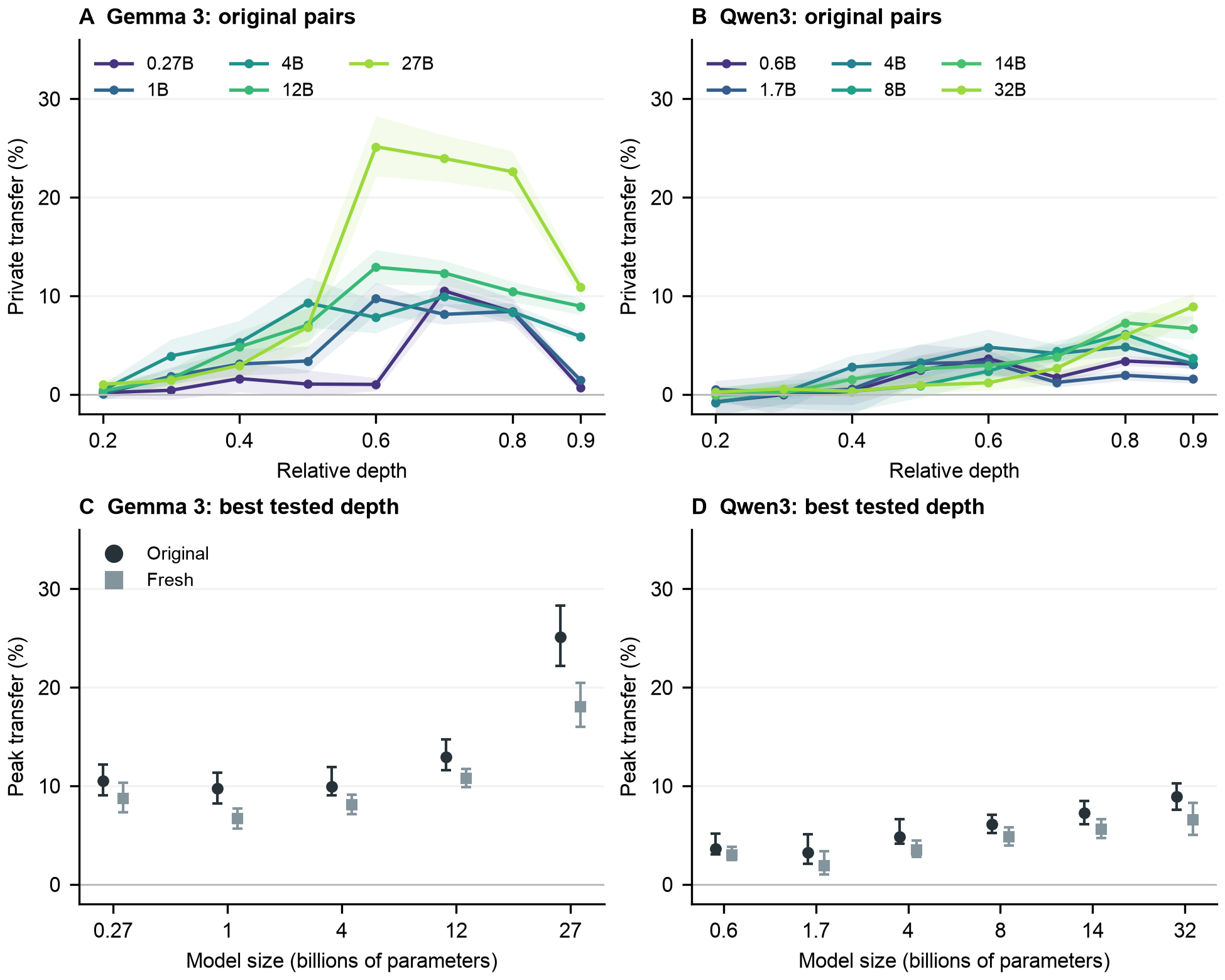}

}

\caption{\label{fig-app-scaling}Private capacity across depth and size.
A, B: each curve is one model size (Gemma 3 pretrained; Qwen3
post-trained) on the original 32 word pairs; height is the percentage of
the natural article-fixed noun contrast transferred by patching one
pre-article state at the indicated relative depth. Shading shows
pointwise 95\% word-pair bootstrap intervals. C, D: maximum transfer
over the eight tested depths for each size on original (circles) and
fresh (squares) pairs, with 95\% bootstrap intervals that reselect the
depth. All panels share the same vertical scale. Gemma 3 27B is higher
across several late depths; Qwen3's smaller size differences are
clearest at the deepest tested depths. The curves do not establish a
shift of information to deeper layers with size; a maximum at 0.9 is a
boundary of this depth grid.}

\end{figure}

Figure~\ref{fig-app-scaling} shows private transfer across fixed
relative depths and each model's best tested depth. Uncertainty uses
4,000 paired word-pair bootstrap resamples; the best tested depth is
reselected in each resample. Intervals describe variation over these
materials, not over independently trained checkpoints.

\textbf{Capacity.} Gemma 3's increase is broadly supported across fixed
relative depths, with a large step from 12B to 27B across several late
layers (Figure~\ref{fig-app-scaling} A). Its peak transfer is 0.105,
0.097, 0.100, 0.129 and 0.251 across the five pretrained sizes; on fresh
pairs it is 0.087, 0.067, 0.081, 0.108 and 0.180. The 27B--12B
peak-transfer difference is positive in all five comparisons across
materials and training stages: on fresh pairs, \(0.073\ [0.053,0.094]\);
on the third set, \(0.068\ [0.050,0.087]\) pretrained and
\(0.076\ [0.045,0.109]\) instruction-tuned. Wrong-target subtraction
preserves the pretrained pattern; the instruction-tuned pattern across
depths is less robust to this control. Qwen3's best tested transfer also
increases (0.036 to 0.089 on original pairs; 0.030 to 0.065 on fresh
pairs), but its smaller increase is most apparent at the deepest tested
layers (Figure~\ref{fig-app-scaling} B, D). This is evidence of
increased private capacity in both families, with different magnitudes
and depth profiles, not a universal scaling law or a causal effect of
parameter count isolated from architecture and training. In particular,
it does not show that Qwen3's information migrates deeper as size
increases.

\textbf{Routing.} We detect no consistent decrease in the share of the
intervention effect transmitted through the article as model size
increases, under either decomposition order. A descriptive 27B dip in
two earlier comparisons was not confirmed on the third set: 27B minus
12B is \(-0.057\ [-0.118,0.046]\) pretrained and
\(0.035\ [-0.058,0.378]\) instruction-tuned. The secondary
article-transfer hypothesis likewise shows no clear scale dependence.
Absence of a detected fall is not evidence of size invariance. Greater
private capacity does not establish greater natural use of that
capacity; this analysis still concerns one task, one binary mediator and
first-token outcomes under interventions.

\clearpage
\section*{NeurIPS Paper Checklist}

\begin{enumerate}

\item {\bf Claims}
    \item[] Question: Do the main claims made in the abstract and introduction accurately reflect the paper's contributions and scope?
    \item[] Answer: \answerYes{} %
    \item[] Justification: The abstract and Section~1 distinguish the scoped S1 relay-and-amplification result from private-route capacity. Support includes the six-cell split, replay/rescue, precision and stochastic-policy audits, natural residual controls, noun-selected planning nodes in Qwen3, a paired 14-family assay with an article-component control and its repetition in Gemma~3 270M--27B and Qwen3 4B--32B, held-out attribution calibration, and residual patches with disjoint development/test prompts; the matched-triad screen conditions on fixed-article efficacy on the evaluation prompts.

\item {\bf Limitations}
    \item[] Question: Does the paper discuss the limitations of the work performed by the authors?
    \item[] Answer: \answerYes{} %
    \item[] Justification: Section~7 scopes the evidence to one sparse feature set, dictionary, and grammatical mediator; distinguishes full-residual capacity interventions from natural sparse mechanisms; distinguishes increased normalized private capacity from monotonic growth and natural use; identifies donor-derived rather than spontaneous routing and states that the 1B route shift depends on article content in the steering vector; notes that the planning-node result rests on Hanna and Ameisen's selection and transcoders and the absence of cross-mediator replication; and limits the binary conditional-policy and gain-prediction claims.

\item {\bf Theory assumptions and proofs}
    \item[] Question: For each theoretical result, does the paper provide the full set of assumptions and a complete (and correct) proof?
    \item[] Answer: \answerNA{} %
    \item[] Justification: The paper uses an exact probability-vector identity and a causal identification observation, but claims no theorem requiring a formal proof.

    \item {\bf Experimental result reproducibility}
    \item[] Question: Does the paper fully disclose all the information needed to reproduce the main experimental results of the paper to the extent that it affects the main claims and/or conclusions of the paper (regardless of whether the code and data are provided or not)?
    \item[] Answer: \answerYes{} %
    \item[] Justification: Sections~3--5 and the appendix specify model, transcoder, package versions, protocols and metrics; per-experiment configurations and summaries will be released with the code. An independent artifact-only runner recomputes both 1B synonym assays, including all 22 paired-candidate eligibility decisions, support checks, intervals, and exact tests, without importing the original analysis code.

\item {\bf Open access to data and code}
    \item[] Question: Does the paper provide open access to the data and code, with sufficient instructions to faithfully reproduce the main experimental results, as described in supplemental material?
    \item[] Answer: \answerNo{} %
    \item[] Justification: The paper and supplement provide exact model and package snapshots, frozen splits, sample sizes, intervention definitions, and statistical procedures. Code, frozen configurations and result files will be released publicly, with the link on the paper's OpenReview page; its documentation maps each claim to its configuration and result file (Appendix~A.1).

\item {\bf Experimental setting/details}
    \item[] Question: Does the paper specify all the training and test details (e.g., data splits, hyperparameters, how they were chosen, type of optimizer) necessary to understand the results?
    \item[] Answer: \answerYes{} %
    \item[] Justification: Section~3 and the appendix give model versions, prompts, frozen splits, layer/strength selection, intervention procedures, and evaluation metrics.

\item {\bf Experiment statistical significance}
    \item[] Question: Does the paper report error bars suitably and correctly defined or other appropriate information about the statistical significance of the experiments?
    \item[] Answer: \answerYes{} %
    \item[] Justification: Main factorial and reference effects use 10,000-resample prompt- or pair-level nonparametric bootstrap intervals; the matched-triad result additionally reports an exact one-sided binomial sign test and an exact paired sign-flip randomization test. Random seeds are averaged within pair before pair-level inference.

\item {\bf Experiments compute resources}
    \item[] Question: For each experiment, does the paper provide sufficient information on the computer resources (type of compute workers, memory, time of execution) needed to reproduce the experiments?
    \item[] Answer: \answerYes{} %
    \item[] Justification: Experiments ran on two Apple silicon workstations, with no external GPU or cluster compute: an M1 (16~GB) for the original experiments, using CPU inference with streamed transcoder loads, and an M4 Max (128~GB, MPS, bfloat16) for models of 4B parameters and above. Recorded runs total about 20 workstation-hours, a lower bound because some early exploratory runs were not timed (Appendix~A.1).
    
\item {\bf Code of ethics}
    \item[] Question: Does the research conducted in the paper conform, in every respect, with the NeurIPS Code of Ethics \url{https://neurips.cc/public/EthicsGuidelines}?
    \item[] Answer: \answerYes{} %
    \item[] Justification: The work analyzes open-weight models on synthetic grammatical prompts and conforms to the NeurIPS Code of Ethics.

\item {\bf Broader impacts}
    \item[] Question: Does the paper discuss both potential positive societal impacts and negative societal impacts of the work performed?
    \item[] Answer: \answerYes{} %
    \item[] Justification: Appendix~A.9 describes the positive methodological impact, the risk of overconfident mechanistic interpretation, and the absence of a direct deployment path.
    
\item {\bf Safeguards}
    \item[] Question: Does the paper describe safeguards that have been put in place for responsible release of data or models that have a high risk for misuse (e.g., pre-trained language models, image generators, or scraped datasets)?
    \item[] Answer: \answerNA{} %
    \item[] Justification: The study introduces no new model or scraped dataset and therefore creates no release-specific high-risk asset.

\item {\bf Licenses for existing assets}
    \item[] Question: Are the creators or original owners of assets (e.g., code, data, models), used in the paper, properly credited and are the license and terms of use explicitly mentioned and properly respected?
    \item[] Answer: \answerYes{} %
    \item[] Justification: We cite Gemma~3, Qwen3, Gemma Scope~2, the Hanna--Ameisen transcoders, circuit-tracer, NNsight, and the source prompt repository. Appendix~A.10 names licenses and terms (Gemma Terms of Use; Qwen3 Apache-2.0; Gemma Scope~2 CC BY~4.0; MIT; Transformers Apache-2.0), pinned snapshots, package versions, and the MIT-licensed Hanna--Ameisen repository commit and checksum.

\item {\bf New assets}
    \item[] Question: Are new assets introduced in the paper well documented and is the documentation provided alongside the assets?
    \item[] Answer: \answerYes{} %
    \item[] Justification: Experiment configs, scripts, and JSON summaries are documented in the repository READMEs, to be released with the code.

\item {\bf Crowdsourcing and research with human subjects}
    \item[] Question: For crowdsourcing experiments and research with human subjects, does the paper include the full text of instructions given to participants and screenshots, if applicable, as well as details about compensation (if any)? 
    \item[] Answer: \answerNA{} %
    \item[] Justification: No crowdsourcing or human-subjects research.

\item {\bf Institutional review board (IRB) approvals or equivalent for research with human subjects}
    \item[] Question: Does the paper describe potential risks incurred by study participants, whether such risks were disclosed to the subjects, and whether Institutional Review Board (IRB) approvals (or an equivalent approval/review based on the requirements of your country or institution) were obtained?
    \item[] Answer: \answerNA{} %
    \item[] Justification: No human-subjects research.

\item {\bf Declaration of LLM usage}
    \item[] Question: Does the paper describe the usage of LLMs if it is an important, original, or non-standard component of the core methods in this research? Note that if the LLM is used only for writing, editing, or formatting purposes and does \emph{not} impact the core methodology, scientific rigor, or originality of the research, declaration is not required.
    \item[] Answer: \answerYes{} %
    \item[] Justification: AI agents assisted with literature synthesis, experimental-design brainstorming and critique, implementation, execution, result aggregation, and manuscript editing. The authors made the final scientific decisions and independently verified the reported experiments, statistics, figures, and citations against frozen artifacts and source papers.

\end{enumerate}

\end{document}